\documentclass[11pt,a4paper,fleqn]{article}

\usepackage[utf8]{inputenc}
\usepackage[T1]{fontenc}

\usepackage[authoryear,longnamesfirst]{natbib}

\usepackage{amsmath}
\usepackage{amssymb}
\usepackage{bm}
\usepackage{booktabs}   
\usepackage{graphicx}   
\usepackage{float}      
\usepackage[a4paper,margin=2.5cm]{geometry}
\usepackage{caption}
\usepackage{fancyhdr}
\usepackage[hidelinks]{hyperref}
\graphicspath{ {figs/} }

\providecommand{\sep}{;\ }

\begin{document}

\title{ZIGAT-MAE: A Context-Conditioned Zero-Inflated Graph Attention Network with Masked Autoencoders for Spatio-Temporal Urban Crime-Risk Forecasting}

\author{Diego Salda\~na-Ulloa\thanks{Email: \texttt{diego.ulloa13@hotmail.com}. ORCID: \href{https://orcid.org/0009-0004-1428-6625}{0009-0004-1428-6625}.}}
\date{}

\maketitle

\begin{abstract}
Predicting localized crime probabilities in massive urban centers faces three interconnected challenges: incident frequencies are severely sparse and dominated by zeros, standard grid architectures overlook robust spatial dependencies between adjacent areas, and incident logs differ significantly in credibility. To address this, we propose ZIGAT-MAE, a graph attention architecture conditioned on contextual factors that estimates near-term crime probabilities across H3 hexagonal spatial networks. Instead of a dedicated temporal module, each vertex synthesizes three distinct inputs (recent dynamic trends, fixed structural properties, and external environmental variables) which are integrated via a dual-layer, edge-weighted graph attention framework and subsequently adjusted by the environmental context using a feature-wise linear modulation (FiLM) mechanism. The network generates parameters for a Zero-Inflated Poisson (ZIP) distribution via dual specialized output heads. These heads accommodate the distinct statistical natures of a localized, highly reliable data feed and a broader, high-frequency stream, and are optimized together via a sparsity-conscious weighted likelihood and dynamically balanced loss functions. To capitalize on urban spatial layouts, the encoder undergoes initial multi-city pretraining utilizing a self-supervised masked autoencoder (MAE) strategy to rebuild hidden static vertex features, coupled with a ``ghost-imputation'' regularization technique that randomly diminishes untrustworthy historical data during learning. When rigorously assessed across nine diverse Mexican metropolitan regions using a strict chronological split preventing data leakage, ZIGAT-MAE achieves an aggregate ROC-AUC of $0.942$. It yields an average precision $194\times$ greater than the baseline prevalence of $3.9\times 10^{-4}$, while maintaining excellent calibration (rate-ECE and Brier scores under $10^{-3}$). Practically, identifying merely the highest-risk $5\%$ of hexagonal vertices during a given time block successfully anticipates roughly $72\%$ of actual incidents, demonstrating a statistically robust improvement over a baseline of fixed historical hotspots. A unified model successfully generalizes across all nine distinct urban landscapes. Furthermore, ablation studies indicate that the self-supervised MAE pretraining and the ZIP-based supervised fine-tuning are synergistic, with the latter elevating the ROC-AUC from $0.600$ to $0.942$. Finally, our evaluation highlights the severe geographic clustering of metropolitan crime (characterized by a Gini coefficient of $0.96$, where the uppermost $5\%$ of locations experience approximately $89\%$ of all documented events), validating both the spatial patterns the architecture leverages and the practical utility of these predictions for strategic resource deployment.
\end{abstract}



\section{Introduction}\label{sec:intro}
Predicting the temporal and spatial occurrence of criminal activity represents an enduring challenge within quantitative criminology and urban data science. Precise, high-resolution predictions are vital for guiding the preemptive and balanced distribution of law enforcement and community safety assets. Traditional analytical tools, including kernel density estimation, generate continuous risk maps but operate under the assumption that events are independent, while relying on static smoothing bandwidths. This restricts their capacity to model the disjointed, network-based geometry of modern urban environments \citep{chainey2008hotspot}. Although contemporary deep-learning frameworks have enhanced predictive performance, localized risk forecasting involves unique statistical characteristics that standard spatio-temporal architectures fail to adequately address.

The primary characteristic is \emph{severe sparsity alongside zero inflation}. If the geographic resolution is fine (such as a local street block or a multi-hundred-meter hexagon) and the time interval is brief (like a daily or shift-level window), the vast bulk of location-time records equal zero, while the instances with actual activity demonstrate over-dispersion \citep{wang2024stmgnnzinb}. Utilizing standard Gaussian or basic Poisson distributions for this type of information results in a mis-specified framework. The architecture becomes heavily skewed by the zero-frequency baseline, yielding overly assured and inadequately calibrated risk estimates. Architectures designed for zero-inflated distributions, which merge a probabilistic structural-zero element with an event-counting mechanism, provide the most appropriate mathematical solution \citep{lambert1992zip}.

The subsequent attribute is \emph{spatial correlation}. Because crime-inducing factors spread across neighboring zones, the vulnerability of a specific region is intrinsically linked to its surroundings. Traditional convolutional networks utilizing uniform matrices recognize local proximity but misrepresent the asymmetrical connectivity of actual city layouts. In contrast, graph neural architectures, specifically those utilizing graph attention, possess the capacity to identify directional, data-informed neighborhood dynamics directly from the underlying relational topology \citep{velickovic2018gat,kipf2017gcn}. This advantage has driven an influx of spatio-temporal graph frameworks dedicated to metropolitan predictions \citep{yu2018stgcn,li2018dcrnn,wu2019graphwavenet}, and more notably, to forecasting illicit activities and emergencies across structured street topologies and spatial meshes \citep{wang2021stcgnn,sui2024dstgat,zubair2025crimehotspot}.

The third complication involves \emph{information heterogeneity}. Real-world incident datasets generally merge a compact flow of rigorously validated, highly trustworthy logs with a massive influx of standard institutional filings of variable accuracy. Processing these dual feeds as a single entity obscures valuable nuances, yet relying exclusively on the premium data sacrifices the immense analytical leverage provided by the broader corpus. Furthermore, external factors (like meteorological conditions and temporal cycles) methodically influence both the magnitude and the geographic distribution of vulnerability. A predictive framework capable of integrating these external variables can dynamically tailor its estimates to the specific circumstances of any given period.

In this study, we present \textbf{ZIGAT-MAE}, a comprehensive architecture designed to tackle these interconnected challenges simultaneously. The system functions upon a network where the vertices represent H3 hexagonal subdivisions \citep{uberh3}, and the weighted connections signify geographic closeness. At each distinct interval and location, the network absorbs three distinct inputs: a rolling short-term historical record, fixed environmental characteristics of the zone, and external situational factors. From these, it calculates the defining parameters of a Zero-Inflated Poisson distribution, yielding a calculated hazard score. The model interprets temporal dynamics inherently through the rolling historical data and external contextual markers, avoiding the need for dedicated time-series components. 

The methodology integrates four primary innovations. (i) A foundational graph attention network with weighted connections disperses insights across adjacent hexagonal borders. (ii) A feature-wise linear modulation (FiLM) mechanism \citep{perez2018film} enables the external conditions to dynamically recalibrate the geographic embeddings, ensuring the network evaluates the same urban landscape uniquely under varying environmental states. (iii) Dual specialized ZIP output channels, dedicated separately to the premium and the mass-volume data feeds, are optimized simultaneously using an adaptive loss-weighting strategy. This allows the robust statistical patterns of the extensive dataset to reinforce the localized premium feed. (iv) The core representation module undergoes initial self-supervised training via an auxiliary objective. Here, a stochastic portion of the fixed vertex characteristics is hidden and subsequently rebuilt, permitting the algorithm to internalize generalized civic topologies prior to any targeted supervised learning. Similar self-supervised initialization paradigms have demonstrated substantial success across diverse fields, ranging from neurological pattern analysis \citep{dong2024brainjepa} to generative environments for self-driving vehicles \citep{zhu2025adljepa}.

The contributions of this work are summarised as follows:
\begin{itemize}
\item We propose ZIGAT-MAE, a context-conditioned graph attention network for crime-risk forecasting over H3 hexagons that integrates edge-weighted spatial attention with FiLM-based environmental modulation.
\item We formulate prediction as a multi-task Zero-Inflated Poisson estimation problem with two source-specific heads and a dynamic loss-balancing scheme, explicitly handling sparsity, over-dispersion and report heterogeneity.
\item We design a masked-autoencoder (MAE-style) self-supervised pretraining stage and a ``ghost-imputation'' regulariser that together stabilise learning under sparse and partially unreliable supervision.
\item We instantiate the model for nine Mexican metropolitan zones under a strict zero-leakage temporal protocol and define a decision-oriented evaluation battery combining ranking, calibration and spatial-consistency criteria.
\end{itemize}

The remainder of the paper is organised as follows. Section~\ref{sec:related} reviews related work. Section~\ref{sec:method} details the architecture and the training procedure. Section~\ref{sec:experiments} reports the experimental study. 

\section{Related Work}\label{sec:related}

\subsection{Spatio-temporal graph networks for urban and crime forecasting}
Graph neural architectures have emerged as the leading framework for spatio-temporal predictions within network-structured domains. Pioneer models integrated graph convolutions with temporal sequence modeling: STGCN alternates spatial graph operations with temporal convolutions \citep{yu2018stgcn}, the diffusion convolutional recurrent network incorporates spatial dissemination as a diffusion mechanism embedded within a recurrent cell structure \citep{li2018dcrnn}, and Graph WaveNet discovers an adaptive adjacency structure concurrently with dilated temporal convolutions \citep{wu2019graphwavenet}. Graph attention mechanisms enhance this approach by substituting static diffusion weights with learned, data-dependent attention scores \citep{velickovic2018gat,brody2022gatv2}. This characteristic is highly advantageous for public safety data, where the dependencies between adjacent zones are inherently directional and varied.

These methodologies have been adapted for predicting law enforcement incidents and public emergencies. STC-GNN simultaneously estimates multiple event classes by propagating information across a combined geographic and thematic graph, thereby modeling cascading correlations between different crime types \citep{wang2021stcgnn}. For street-level analysis, an advanced spatio-temporal graph attention framework has been deployed to predict emergency dispatch calls, focusing on the dynamic nature of node attributes during the neighborhood aggregation phase \citep{sui2024dstgat}. Similarly, localized spatial graph convolutional frameworks applied to urban grids have demonstrated superior performance over traditional kernel density estimation and support vector machine benchmarks for classification tasks, while generating transparent risk maps \citep{zubair2025crimehotspot}. Although our research adopts the foundational graph attention framework of these approaches, it diverges in three critical aspects: it explicitly structures the geographic representation around external contextual variables, it computes an entire zero-inflated probability distribution rather than a discrete classification, and it integrates two separate incident reporting streams characterized by contrasting levels of fidelity.

\subsection{Zero-inflated count modelling on graphs}
At high spatial resolutions, incident frequencies exhibit extreme sparsity and over-dispersion, conflicting directly with the foundational premises of standard Gaussian and basic Poisson frameworks. The zero-inflated Poisson (ZIP) architecture introduced by \citet{lambert1992zip} integrates a structural zero probability mass with a standard Poisson distribution, while the zero-inflated negative binomial (ZINB) variant further accommodates severe over-dispersion. An expanding body of research is actively incorporating these probabilistic outputs within graph neural architectures. For instance, STMGNN-ZINB models a ZINB distribution utilizing integrated convolutional and diffusion layers to achieve uncertainty-calibrated incident forecasting \citep{wang2024stmgnnzinb}. Within proactive law enforcement, the FASE methodology merges a Graph WaveNet-inspired spatio-temporal structure with a multivariate self-exciting mechanism and a ZINB output layer, subsequently analyzing equity in the practical deployment of police assets \citep{barman2026fase}.

Outside of criminology, probabilistic decoders featuring ZINB and standard negative-binomial layers have been deployed for well-calibrated epidemic predictions across complex human mobility networks \citep{liu2026stgatdisease}, while zero-inflated regression modules have been paired with fundamental graph convolutions to process generalized sparse matrices \citep{jun2026zisgc}. This identical statistical pattern extends beyond urban science entirely: within genomics, a ZINB-based graph autoencoder is utilized to filter noise from intensely sparse single-cell RNA sequencing arrays \citep{zhang2024sczag}. Conversely, our proposed framework specifically utilizes a zero-inflated \emph{Poisson} formulation as its core probabilistic mechanism. Although negative-binomial adaptations remain prevalent for vastly over-dispersed datasets, a rigorous evaluation of the empirical variance-to-mean ratio (VMR) concerning our strictly positive incident logs conclusively validates the Poisson selection: the mean VMR for active records is $0.74$ within the high-fidelity datasets (spanning $0.45$ to $1.32$) and merely $0.11$ within the high-frequency logs. Given that the strictly positive observations do not exhibit the extreme over-dispersion (VMR $\gg 1$) required to justify a negative-binomial parameterization, the ZIP approach guarantees a precise, robust convergence while avoiding unnecessary architectural complexity.

\subsection{Self-supervised pretraining and predictive architectures}
Self-supervised pretraining minimizes reliance on limited labeled datasets by extracting robust representations directly from the inherent structure of the underlying data. Traditional masked autoencoders reconstruct obscured segments of the input directly within the original pixel or feature space \citep{he2022mae}, whereas joint-embedding predictive architectures project and predict the embeddings of hidden regions within a learned latent space \citep{lecun2022path,assran2023ijepa}. Our initialization phase is guided by this masked-prediction paradigm; however, to accommodate the heterogeneous and partially imputed node characteristics of the urban network, it reconstructs hidden static node features directly within the input space, adhering to a masked autoencoder framework rather than executing predictions within an abstracted latent space.

\subsection{Context conditioning, point processes and operational concerns}
Criminal activity demonstrates contagious, near-repeat tendencies historically analyzed via Hawkes point processes \citep{hawkes1971,mohler2011selfexciting}; this self-triggering behavior supplies a temporal counterpart to the geographic propagation modeled by graph attention. To enable external variables to dynamically modify the geographic embeddings, we implement feature-wise linear modulation \citep{perez2018film}, which guides the architecture by generating affine scaling and shifting adjustments based on a contextual input vector. Ultimately, since such predictive tools directly inform the deployment of public assets, their assessment must evaluate not merely raw precision, but also probabilistic calibration, geographic coherence, and the fairness of the resulting distributions \citep{lum2016predict,barman2026fase}. These operational requirements dictate the practical, policy-aligned evaluation criteria detailed throughout Section~\ref{sec:experiments}.

\section{The ZIGAT-MAE Model}\label{sec:method}

\subsection{Problem formulation}\label{sec:problem}
We represent each metropolitan zone as a static, weighted, undirected graph $G=(\mathcal{V},\mathcal{E})$ in which a vertex $v\in\mathcal{V}$ is an H3 hexagonal cell and an edge $(u,v)\in\mathcal{E}$ connects spatially proximate cells. Each edge carries a non-negative scalar weight $e_{uv}\in\mathbb{R}_{\ge 0}$ that encodes proximity, supplied to the attention mechanism as an edge attribute. Time is discretised into ordered periods $t=1,\dots,T$ (e.g.\ daily shifts). 

For every vertex $v$ and period $t$ the model observes three feature blocks:
\begin{itemize}
\item a dynamic history $\mathbf{x}^{h}_{v,t}\in\mathbb{R}^{d_h}$, summarising recent activity in the cell;
\item static structural attributes $\mathbf{x}^{s}_{v}\in\mathbb{R}^{d_s}$, fixed in time, describing the cell;
\item an exogenous context $\mathbf{x}^{c}_{v,t}\in\mathbb{R}^{d_c}$, capturing environmental and calendar conditions.
\end{itemize}
The model captures temporal structures implicitly via the history and context blocks. Furthermore, we assume the shift-$t$ context is known before shift $t$ (e.g., weather forecasts and pre-defined calendar events), making this a genuine forward-looking forecast. 

The target $y_{v,t}\in\mathbb{Z}_{\ge 0}$ is the crime count in cell $v$ during period $t$. Given the three feature blocks and the graph, the model predicts the parameters of a count distribution over $y_{v,t}$, from which an expected risk is obtained and used to rank cells. Because the data are dominated by zeros and the non-zero counts are over-dispersed, we model the target with a Zero-Inflated Poisson distribution \eqref{eq:zip}.

\subsection{Architecture overview}\label{sec:arch}
ZIGAT-MAE consists of a shared trunk and a set of task-specific heads. The trunk (i) encodes the history and static blocks into a common space and concatenates them into an initial vertex representation; (ii) propagates this representation across the graph with two edge-weighted attention layers and a residual connection; (iii) encodes the context block and uses it to modulate both the pre- and post-propagation representations through FiLM; and (iv) fuses the modulated representations with the context into a final vertex embedding. The heads then map this embedding either to reconstructed attributes (during self-supervised pretraining) or to the parameters of a Zero-Inflated Poisson distribution (during supervised training and inference). The remainder of this subsection details each component.


\paragraph{\textbf{Multi-modal encoders:}}
The history and static blocks are first projected to a common hidden dimension $d$ by linear encoders, each followed by layer normalisation \citep{ba2016layernorm} and a SiLU non-linearity \citep{elfwing2018silu}:

\begin{align}
\mathbf{h}^{h}_{v} &= \mathrm{SiLU}\!\left(\mathrm{LN}\!\left(\mathbf{W}_h\,\tilde{\mathbf{x}}^{h}_{v,t}\right)\right), \\
\mathbf{h}^{s}_{v} &= \mathrm{SiLU}\!\left(\mathrm{LN}\!\left(\mathbf{W}_s\,\tilde{\mathbf{x}}^{s}_{v}\right)\right),
\end{align}

where $\tilde{\mathbf{x}}$ denotes the (possibly masked) input described below in the self-supervised pretraining and ghost-imputation regularisation paragraphs. To discourage over-reliance on any single static attribute and to encourage spatial smoothing, dropout is applied to the static input and a spatial dropout is applied to $\mathbf{h}^{s}_{v}$. The initial vertex representation is the concatenation

\begin{equation}
\mathbf{h}^{(0)}_{v} = \big[\,\mathbf{h}^{h}_{v}\;\Vert\;\mathbf{h}^{s}_{v}\,\big] \in \mathbb{R}^{2d}.
\end{equation}

The context block is encoded by a two-layer perceptron with layer normalisation and SiLU activations into a context vector $\mathbf{c}_{v}\in\mathbb{R}^{d}$.

\paragraph{\textbf{Edge-weighted graph attention backbone:}}
Spatial dependence is modelled by two stacked graph attention layers \citep{velickovic2018gat} that consume the scalar edge weight as an edge attribute. For a layer with multiple attention heads, the representation of vertex $v$ is updated by attending over its neighbours $\mathcal{N}(v)$,

\begin{equation}
\mathbf{h}'_{v} = \big\Vert_{k=1}^{K}\;\sigma\!\Big(\sum_{u\in\mathcal{N}(v)\cup\{v\}} \alpha^{k}_{vu}\,\mathbf{W}^{k}\mathbf{h}_{u}\Big),
\end{equation}

where $K$ is the number of heads, $\Vert$ denotes concatenation, and the attention coefficient $\alpha^{k}_{vu}$ is computed from the transformed endpoints and the edge weight $e_{vu}$ and normalised over the neighbourhood with a softmax. Each layer is followed by layer normalisation and a SiLU activation. A linear projection aligns the dimensionality of $\mathbf{h}^{(0)}_{v}$ to the output space so that a residual connection can be added after the second layer,

\begin{equation}
\mathbf{h}^{\mathrm{sp}}_{v} = \mathrm{SiLU}\!\left(\mathrm{GAT}_2\big(\mathrm{GAT}_1(\mathbf{h}^{(0)})\big)_{v} + \mathbf{W}_r\,\mathbf{h}^{(0)}_{v}\right),
\end{equation}

which stabilises optimisation and preserves vertex-local information that pure message passing may over-smooth.

\paragraph{\textbf{Context-conditioned FiLM modulation:}}
To let the environmental context reshape the spatial representation, we apply feature-wise linear modulation \citep{perez2018film}. From the context vector $\mathbf{c}_{v}$ the model predicts an affine, feature-wise scale and shift for two targets: the propagated spatial representation $\mathbf{h}^{\mathrm{sp}}_{v}$ and the pre-propagation vertex representation $\mathbf{h}^{(0)}_{v}$. For a generic target $\mathbf{h}$ with scale and shift networks $\bm{\gamma}(\cdot)$ and $\bm{\beta}(\cdot)$,

\begin{equation}
\mathrm{FiLM}(\mathbf{h}\mid\mathbf{c}) = \bm{\gamma}(\mathbf{c}) \odot \mathbf{h} + \bm{\beta}(\mathbf{c}),
\qquad
\bm{\gamma}(\mathbf{c}) = 2\,\sigma\!\left(\mathbf{W}_{\gamma}\mathbf{c}\right),
\end{equation}

where $\odot$ is the element-wise product and the bounded gate $\bm{\gamma}\in(0,2)$ keeps the modulation stable around the identity. Writing $\mathbf{h}^{\mathrm{sp,mod}}_{v}=\mathrm{FiLM}(\mathbf{h}^{\mathrm{sp}}_{v}\mid\mathbf{c}_{v})$ and $\mathbf{h}^{(0),\mathrm{mod}}_{v}=\mathrm{FiLM}(\mathbf{h}^{(0)}_{v}\mid\mathbf{c}_{v})$, the final vertex embedding fuses both modulated representations with the context,

\begin{equation}
\mathbf{z}_{v} = \big[\,\mathbf{h}^{\mathrm{sp,mod}}_{v}\;\Vert\;\mathbf{h}^{(0),\mathrm{mod}}_{v}\;\Vert\;\mathbf{c}_{v}\,\big].
\end{equation}

\paragraph{\textbf{Zero-Inflated Poisson heads:}\label{sec:zip}}
Each supervised head maps the fused embedding $\mathbf{z}_{v}$ to two scalars, a structural-zero logit and a rate logit, which parameterise a Zero-Inflated Poisson distribution \citep{lambert1992zip}. With $\pi_{v}=\sigma(s^{\pi}_{v})\in(0,1)$ the structural-zero probability and $\lambda_{v}=\exp(s^{\lambda}_{v})>0$ the Poisson rate, the probability mass function is

\begin{equation}
P(y_{v}) =
\begin{cases}
\pi_{v} + (1-\pi_{v})\,e^{-\lambda_{v}}, & y_{v}=0,\\[4pt]
(1-\pi_{v})\,\dfrac{\lambda_{v}^{\,y_{v}}\,e^{-\lambda_{v}}}{y_{v}!}, & y_{v}>0,
\end{cases}
\label{eq:zip}
\end{equation}

and the expected count, used as the operational risk score for ranking cells, is

\begin{equation}
\widehat{r}_{v} = \mathbb{E}[y_{v}] = (1-\pi_{v})\,\lambda_{v}.
\label{eq:risk}
\end{equation}
To stabilise training the logits are clamped to safe ranges before the sigmoid and exponential transforms, and the output biases are initialised from the global base rate so that the model starts from a calibrated prior.

The model carries \emph{two} heads, designed to process two distinct statistical signals: a \textit{premium} stream and a \textit{volume} stream. The premium head captures an unstructured, localized reporting signal, whereas the volume head captures a highly structured, macroscopic data stream. They share the entire trunk (encoders, attention backbone, and FiLM modulation) so that the generalized representations learned from the high-volume stream act as a robust prior for the localized signal. Keeping the output mappings separate ensures the model respects the varying noise and frequency profiles of each modality. All headline metrics in the evaluations are computed strictly on the premium target.

\paragraph{\textbf{Sparsity-aware weighted likelihood:}}
The heads are trained by minimising the negative log-likelihood of the ZIP model in \eqref{eq:zip}. Because positive observations are rare, an unweighted likelihood is dominated by the zero class and yields under-confident rates. We therefore up-weight the contribution of the non-zero observations by a factor $w>1$. Writing the zero and non-zero log-likelihoods as

\begin{align}
\ell^{0}_{v} &= \log\!\big(\pi_{v} + (1-\pi_{v})e^{-\lambda_{v}}\big),\\
\ell^{+}_{v} &= \log(1-\pi_{v}) + y_{v}\log\lambda_{v} - \lambda_{v} - \log\Gamma(y_{v}+1),
\end{align}

the per-vertex loss for a head is

\begin{equation}
\mathcal{L}_{\mathrm{ZIP}} = -\frac{1}{|\mathcal{V}|}\sum_{v\in\mathcal{V}}\Big[\mathbb{1}[y_{v}=0]\,\ell^{0}_{v} + w\,\mathbb{1}[y_{v}>0]\,\ell^{+}_{v}\Big].
\label{eq:loss}
\end{equation}

The weight $w$ trades off recall on rare positive cells against the calibration of the zero mass and is exposed as a hyperparameter.

\paragraph{\textbf{Multi-source co-training with dynamic balancing:}}
At each optimisation step the premium head is evaluated on a batch from the reliable stream, producing $\mathcal{L}^{p}_{\mathrm{ZIP}}$, and, when available, the volume head is evaluated on a batch from the official stream, producing $\mathcal{L}^{v}_{\mathrm{ZIP}}$. Because the two losses live on different scales, they are combined with a dynamic weight that normalises the volume term relative to the premium term,

\begin{equation}
\mathcal{L} = \mathcal{L}^{p}_{\mathrm{ZIP}} + \rho\,\frac{\mathrm{sg}\!\left[\mathcal{L}^{p}_{\mathrm{ZIP}}\right]}{\mathrm{sg}\!\left[\mathcal{L}^{v}_{\mathrm{ZIP}}\right]+\epsilon}\,\mathcal{L}^{v}_{\mathrm{ZIP}},
\label{eq:cotrain}
\end{equation}

where $\mathrm{sg}[\cdot]$ is the stop-gradient operator, $\epsilon$ is a small constant, and $\rho$ controls the overall influence of the volume stream. The premium stream therefore remains the anchor objective while the volume stream contributes auxiliary supervision at a comparable magnitude.

\paragraph{Self-supervised pretraining}\label{sec:pretrain}
Before supervised training, the shared trunk is pretrained on a self-supervised masked-autoencoder (MAE-style) pretext task that learns the structure of the urban graph from unlabelled signal \citep{he2022mae}. At each step a random subset $\mathcal{M}\subset\mathcal{V}$ of vertices has its static attributes masked (set to zero), and a dedicated reconstruction head predicts the original attributes of the masked vertices from the propagated, context-modulated representation. The pretext objective is a weighted mean-squared error that emphasises informative non-zero attributes,

\begin{equation}
\mathcal{L}_{\mathrm{pre}} = \frac{1}{|\mathcal{M}|}\sum_{v\in\mathcal{M}} \omega_{v}\,\big\lVert \widehat{\mathbf{x}}^{s}_{v} - \mathbf{x}^{s}_{v}\big\rVert_{2}^{2},
\qquad
\omega_{v} = \begin{cases} w_{\mathrm{pre}}, & \mathbf{x}^{s}_{v}\neq 0,\\ 1, & \text{otherwise.}\end{cases}
\end{equation}

Reconstruction is performed in input attribute space, which suits the heterogeneous and partly imputed static features of the urban graph. Pretraining is anchored on the larger high-volume stream to maximise the amount of structure seen by the encoder, with the reliable stream interleaved as a secondary signal. The pretrained weights initialise the supervised stage.

\paragraph{\textbf{Ghost-imputation regularisation}}\label{sec:ghost}
Part of the historical signal originates from records whose time of occurrence is unknown and has been imputed during preprocessing rather than observed; over-fitting to these ``ghost'' values would harm generalisation. The history block carries, as its last component, a non-negative score $g_{v}\ge 0$ that measures the temporally decayed amount of recent activity in cell $v$ attributable to such imputed records, so that $g_{v}$ is small when the recent history is dominated by reliably timed events and large when it is dominated by ghosts. During training we exploit this score to suppress untrustworthy history: a single Bernoulli mask is sampled per vertex with drop probability $p_{v}=\tfrac{1}{2}\min(g_{v},\,1)$ and broadcast across the vertex's entire history vector $\mathbf{x}^{h}_{v,t}$, so that cells whose recent history is largely imputed have that history partially and stochastically zeroed. Because $g_{v}$ is an unbounded decayed count rather than a normalised rate, the scaling by $1/2$ together with the upper bound caps the suppression at one half even when ghost activity is high. The mechanism down-weights unreliable history exactly where it is least trustworthy and acts as a targeted regulariser; it is active only at training time, and the full history is used at inference.

\paragraph{\textbf{Inference and risk stratification:}}
At inference, the premium head produces $(\pi_{v},\lambda_{v})$ for every cell, from which the expected risk $\widehat{r}_{v}$ in \eqref{eq:risk} is computed and used to rank cells within a zone and period. Ranked risks are stratified into operational alert tiers by selecting the top fraction of cells (for example, the top $1\%$, $5\%$ and $10\%$), and the concentration of realised incidents within each tier characterises the practical value of the forecast. Consistent with the decision-oriented setting, the intended evaluation combines a ranking and detection view (precision--recall area under the curve, normalised discounted cumulative gain at a cut-off, and recall and lift within the top alert tiers), a calibration view (expected calibration error between predicted risk and realised frequency, and Spiegelhalter's $Z$ test \citep{spiegelhalter1986} for overall binary probability calibration), and a spatial-consistency view (Moran's~$I$ of the residuals to verify that spatial structure has been captured rather than left in the error) \citep{jarvelin2002ndcg,moran1950}. The quantitative results obtained under this protocol are reported next.

\section{Experiments and Results}\label{sec:experiments}

We evaluate ZIGAT-MAE on a held-out test partition drawn from nine Mexican metropolitan zones. The evaluation is deliberately decision-oriented: beyond aggregate discrimination we report ranking-based operational metrics, probabilistic calibration, the spatial consistency of the residuals, temporal robustness across a six-month horizon, and an ablation that isolates the contribution of supervised fine-tuning over the self-supervised backbone. All confidence intervals and significance tests use a clustered resampling scheme that respects the spatio-temporal dependence of the observations (Section~\ref{sec:eval-protocol}).

\subsection{Datasets and study area}\label{sec:data}
The study covers nine metropolitan zones of Mexico, each represented as a static weighted graph of H3 hexagonal cells. Time is discretised into eight-hour shifts (three periods per day: \emph{Early morning} 00--08h, \emph{Daytime} 08--16h, \emph{Evening} 16--24h). The unit of analysis throughout is therefore a single hexagon during a single shift, and the target $y_{v,t}$ is the corresponding reported crime count from the \emph{premium} stream. The premium and volume streams consist of static and dynamic features that include the weather. The data contains crimes related to structural, vehicular, pedestrian, and commercial events.

The graphs range from $996$ cells (Puebla) to $4196$ cells (Guanajuato); zone sizes and test-set event counts are summarised in Table~\ref{tab:master}. These nine graphs are disconnected components with no cross-city edges. Each zone is split chronologically with a strict zero-leakage cutoff, in the $70/15/15$ proportion used during training and applied by index to every zone. For the reference zone the $T=3765$ periods divide into $2635$ training, $564$ validation and $566$ test periods; the last training period (the leakage barrier) is the shift of \mbox{29 May 2025}, and the held-out test window runs from \mbox{3 December 2025} to \mbox{9 June 2026}, the validation block occupying the intervening months. Because the zones have slightly different period counts, the test indices are clipped per zone exactly as in training, so the per-zone test windows differ by a few shifts. The pooled test set comprises \textbf{11{,}105{,}479} hexagon--shift observations containing \textbf{4{,}335} reported premium-stream crimes, an event prevalence of $3.9\times10^{-4}$ (about one positive cell in every two thousand). This extreme sparsity, with zero-inflation in excess of $92\%$ of cells (Section~\ref{sec:concentration}), is the defining statistical challenge of the task and frames the interpretation of every metric below.

\subsection{Evaluation protocol and metrics}\label{sec:eval-protocol}
Cells are ranked within each zone and period by the expected ZIP risk $\widehat{r}_{v}$ of \eqref{eq:risk}. We group the metrics into four families.

\emph{Discrimination.} The area under the ROC curve (ROC-AUC) and the average precision (AP) measure the separation of crime from no-crime hexagon--shifts. Because the positive class is rare, AP is reported against the no-skill baseline given by the prevalence, and the normalised discounted cumulative gain at the top $5\%$ (NDCG@5\%) summarises the ordering quality of the highest-risk cells \citep{jarvelin2002ndcg}.

\emph{Operational hotspot detection.} For each top fraction $k\in\{1,5,10,20\}\%$ we report the recall (share of crimes falling inside the flagged cells) and the predictive accuracy index (PAI, equivalently the lift over a uniform allocation). These are computed both pooled over the test set and, in the operationally faithful form, \emph{averaged per period}: each shift the system flags the top-$k\%$ of that shift's map and we average the resulting recall and lift across periods. The reference is a static \emph{historical-hotspot} baseline that ranks cells by their mean count over the training window, i.e.\ a memorised yesterday's-hotspots map.

\emph{Calibration.} We report the expected calibration error of the predicted intensity against the realised count (ECE$_r$) and of the predicted occurrence probability $P(y_{v}\!\ge\!1)$ against the observed frequency (ECE$_p$), together with the Brier score.

\emph{Spatial and temporal consistency.} Moran's~$I$ of the residual field (defined as the difference between the realized count and the predicted expected rate over the test periods) \citep{moran1950} tests whether spatial structure has been absorbed by the model or left in the error, and a Mann--Kendall trend test on the per-period scores quantifies degradation over the test horizon. Because hexagon--shift observations are spatially and temporally dependent, an i.i.d.\ bootstrap would understate uncertainty. All $95\%$ intervals and the model-versus-baseline tests therefore use a \emph{cluster bootstrap} over (zone, period) blocks with $B=500$ resamples; spatial-autocorrelation and label-permutation significance use permutation tests. Point estimates are computed on the full data.

\subsection{Implementation details}\label{sec:impl}
A single set of weights is trained jointly over the multi-city graph and evaluated on every zone. Our ZIGAT-MAE architecture was instantiated with a hidden dimension $d=128$, $K=4$ attention heads, and spatial dropout probabilities between $0.2$ and $0.4$. To handle the severe sparsity, the non-zero weight for the likelihood $w$ was set to $15.0$, and the dynamic balancing ratio $\rho$ for the volume head was anchored at $0.20$. The model was trained using AdamW \citep{loshchilov2019adamw,kingma2015adam} across two stages: a self-supervised MAE pretraining phase for $100$ epochs (learning rate $2\times10^{-3}$) followed by supervised fine-tuning (learning rate $1\times10^{-3}$) with early stopping on validation PR-AUC. Inference is deterministic (the stochastic ghost-imputation masking of Section~\ref{sec:ghost} is disabled at test time), runs on a single CUDA device, and uses only the premium head \eqref{eq:zip}. The checkpoint evaluated here was trained with the sparsity-aware weighted likelihood of \eqref{eq:loss} and the multi-source co-training of \eqref{eq:cotrain}; all reported numbers come from the same fine-tuned model.

\subsection{Main results}\label{sec:results}
\begin{figure}[t]
  \centering
  \begin{minipage}[t]{0.49\linewidth}\centering
    \includegraphics[width=\linewidth]{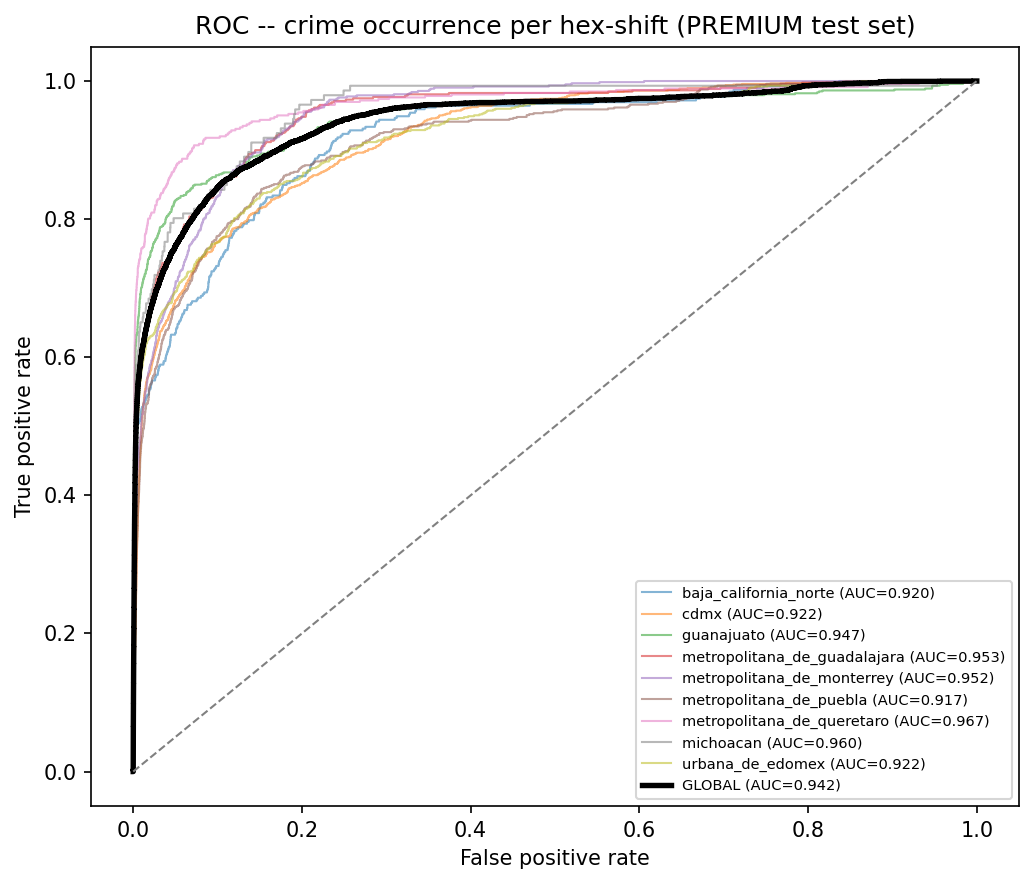}\\[-1pt]
    {\footnotesize (a)}
  \end{minipage}\hfill
  \begin{minipage}[t]{0.49\linewidth}\centering
    \includegraphics[width=\linewidth]{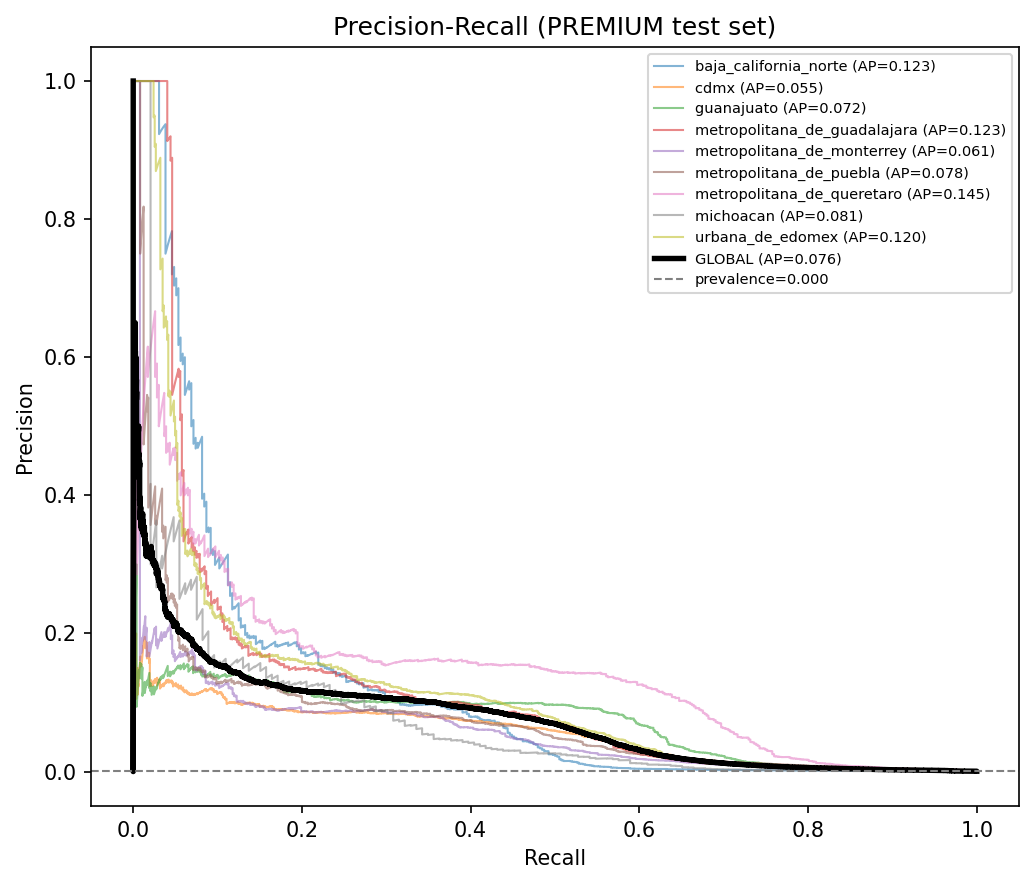}\\[-1pt]
    {\footnotesize (b)}
  \end{minipage}
  \caption{Discrimination on the pooled test set and per zone. (a) ROC curves; (b) precision--recall curves. The black curve is the pooled result; the dashed line in (b) marks the prevalence (no-skill) level. Despite a positive rate below $3.9\times10^{-4}$, the model separates crime from no-crime hexagon--shifts well above chance in every zone.}
  \label{fig:roc_pr}
\end{figure}

\begin{figure}[t]
  \centering
  \includegraphics[width=\linewidth]{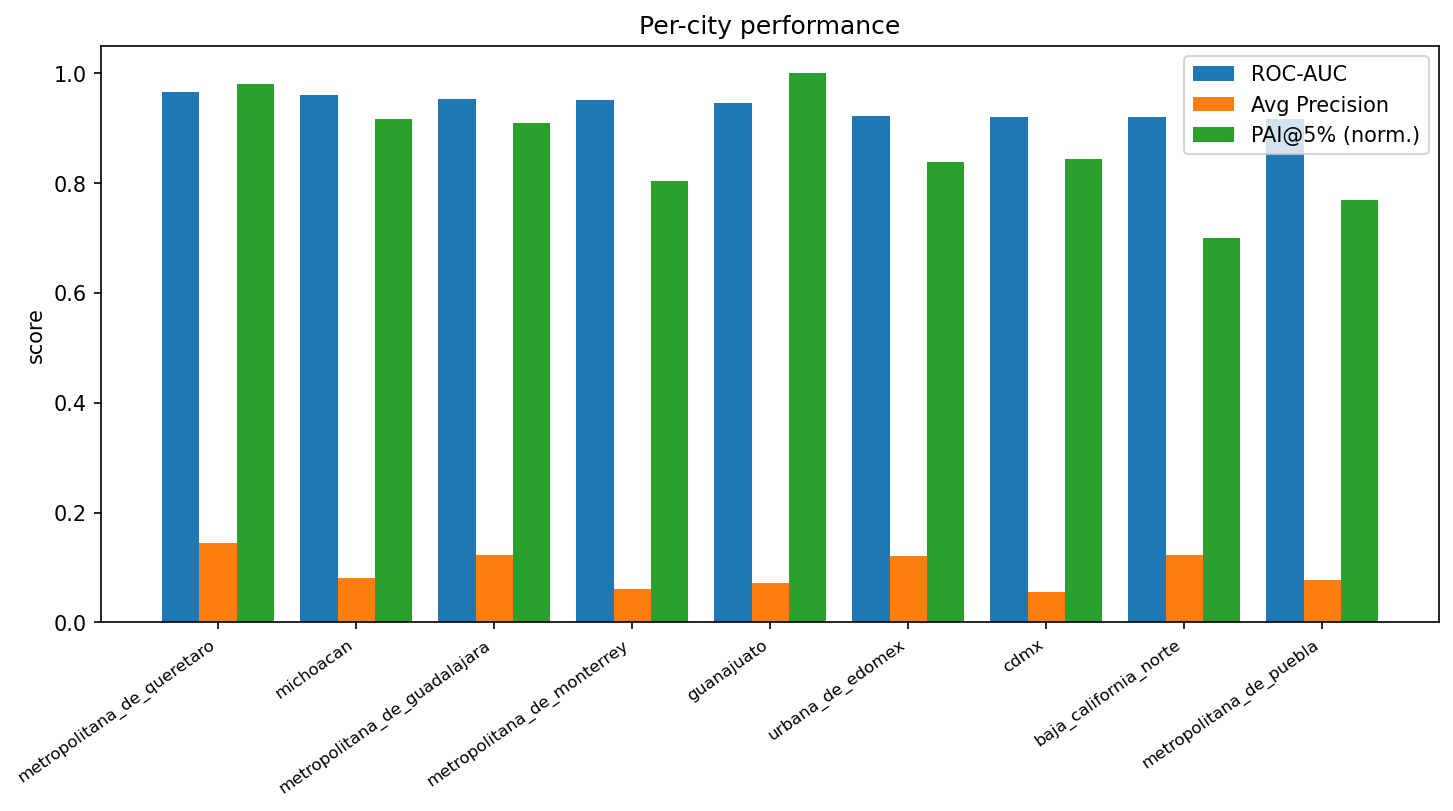}
  \caption{Per-zone discrimination (ROC-AUC, average precision) and normalised PAI at the top $5\%$. Discrimination is uniformly high; the better-resolved zones (Quer\'etaro, Guanajuato, Michoac\'an) combine high AUC with the largest top-tier lift, whereas the densest, most diffuse zones (Puebla, CDMX) are comparatively harder.}
  \label{fig:percity}
\end{figure}

Table~\ref{tab:master} reports the headline metrics globally and per zone, and Figure~\ref{fig:roc_pr} shows the corresponding ROC and precision--recall curves. Pooled over all zones the model attains $\text{ROC-AUC}=0.942$ ($95\%$ cluster-bootstrap CI $0.938$--$0.947$), with a consistent per-zone range from $0.917$ (Puebla) to $0.967$ (Quer\'etaro). Average precision is $0.076$ ($95\%$ CI $0.069$--$0.084$); although small in absolute terms, this is a $194\times$ improvement over the no-skill prevalence of $3.9\times10^{-4}$, the appropriate yardstick for a problem with a positive rate below one in two thousand. Note that performance point estimates for zones with very few test events (e.g., Michoacán, Baja California) carry wider uncertainty. The per-zone discrimination is visualised in Figure~\ref{fig:percity}. The hardest zones are precisely the densest and least concentrated ones (CDMX and Puebla, with the two highest prevalences), while the sparsest and most concentrated zones (Michoac\'an, Guanajuato, Quer\'etaro) are the easiest to rank, an early indication that the model is exploiting the strong spatial concentration of crime.

\begin{table}[t]
\centering
\caption{Headline test-set metrics, pooled (\textsc{Global}) and per zone. $N_{\text{obs}}$ is the number of hexagon--shift observations and Events the number of reported crimes; Prev.\ is the event prevalence ($\times10^{-4}$). R@$k$ and PAI@$k$ are the pooled recall and predictive accuracy index (lift) at the top-$k\%$ of cells. NLL$_{\text{ZIP}}$ is the mean zero-inflated-Poisson negative log-likelihood and ECE$_r$ the intensity calibration error. Best per column in \textbf{bold} (excluding the \textsc{Global} row).}
\label{tab:master}
\resizebox{\textwidth}{!}{%
\begin{tabular}{lrrrrrrrrrr}
\toprule
Zone & $N_{\text{obs}}$ & Events & Prev. & ROC-AUC & AP & R@5\% & PAI@5\% & R@10\% & NLL$_{\text{ZIP}}$ & ECE$_r$ \\
\midrule
\textsc{Global} & 11{,}105{,}479 & 4{,}335 & 3.90 & 0.942 & 0.076 & 0.806 & 16.13 & 0.881 & 0.0026 & 0.00070 \\
\midrule
Baja California (N.)        & 1{,}498{,}202 & 263 & 2.62 & 0.920 & 0.123 & 0.630 & 12.59 & 0.724 & 0.0016 & 0.00055 \\
CDMX                        &   931{,}209 & 998 & 12.52 & 0.922 & 0.055 & 0.758 & 15.16 & 0.841 & 0.0066 & 0.00156 \\
Guanajuato                  & 2{,}374{,}936 & 631 & 3.09 & 0.947 & 0.072 & \textbf{0.899} & \textbf{17.98} & 0.917 & 0.0017 & 0.00059 \\
Guadalajara (metro)         & 1{,}355{,}704 & 346 & 3.84 & 0.953 & 0.123 & 0.817 & 16.35 & 0.893 & 0.0018 & 0.00053 \\
Monterrey (metro)           &   887{,}040 & 542 & 7.08 & 0.952 & 0.061 & 0.723 & 14.46 & 0.851 & 0.0040 & 0.00078 \\
Puebla (metro)              &   557{,}760 & 659 & 13.09 & 0.917 & 0.078 & 0.692 & 13.85 & 0.786 & 0.0075 & 0.00116 \\
Quer\'etaro (metro)         & 1{,}205{,}504 & 263 & 3.83 & \textbf{0.967} & \textbf{0.145} & 0.882 & 17.64 & \textbf{0.934} & 0.0014 & 0.00053 \\
Michoac\'an                 & 1{,}366{,}264 & 111 & 1.07 & 0.960 & 0.081 & 0.824 & 16.47 & 0.843 & \textbf{0.0008} & \textbf{0.00035} \\
Edomex (urban)              &   928{,}860 & 522 & 8.03 & 0.922 & 0.120 & 0.753 & 15.06 & 0.828 & 0.0037 & 0.00097 \\
\bottomrule
\end{tabular}}
\end{table}

\begin{figure}[t]
  \centering
  \begin{minipage}[t]{0.49\linewidth}\centering
    \includegraphics[width=\linewidth]{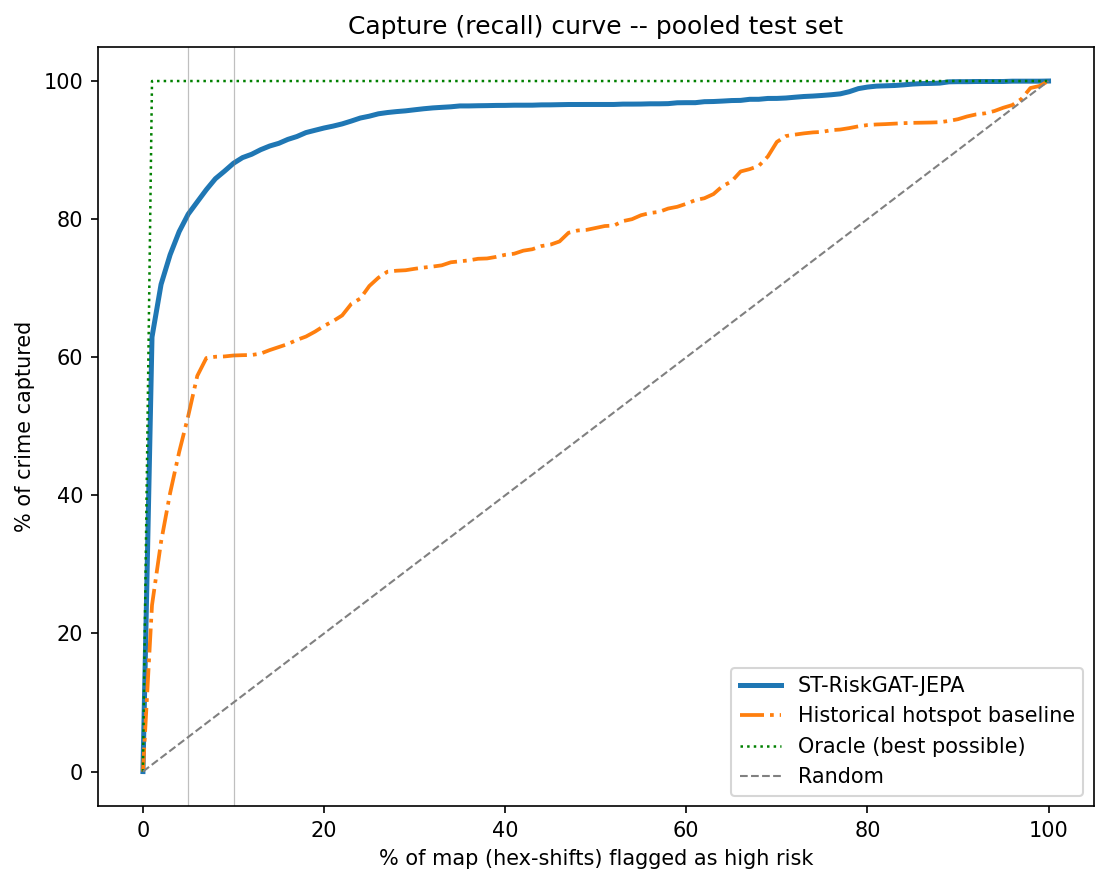}\\[-1pt]
    {\footnotesize (a)}
  \end{minipage}\hfill
  \begin{minipage}[t]{0.49\linewidth}\centering
    \includegraphics[width=\linewidth]{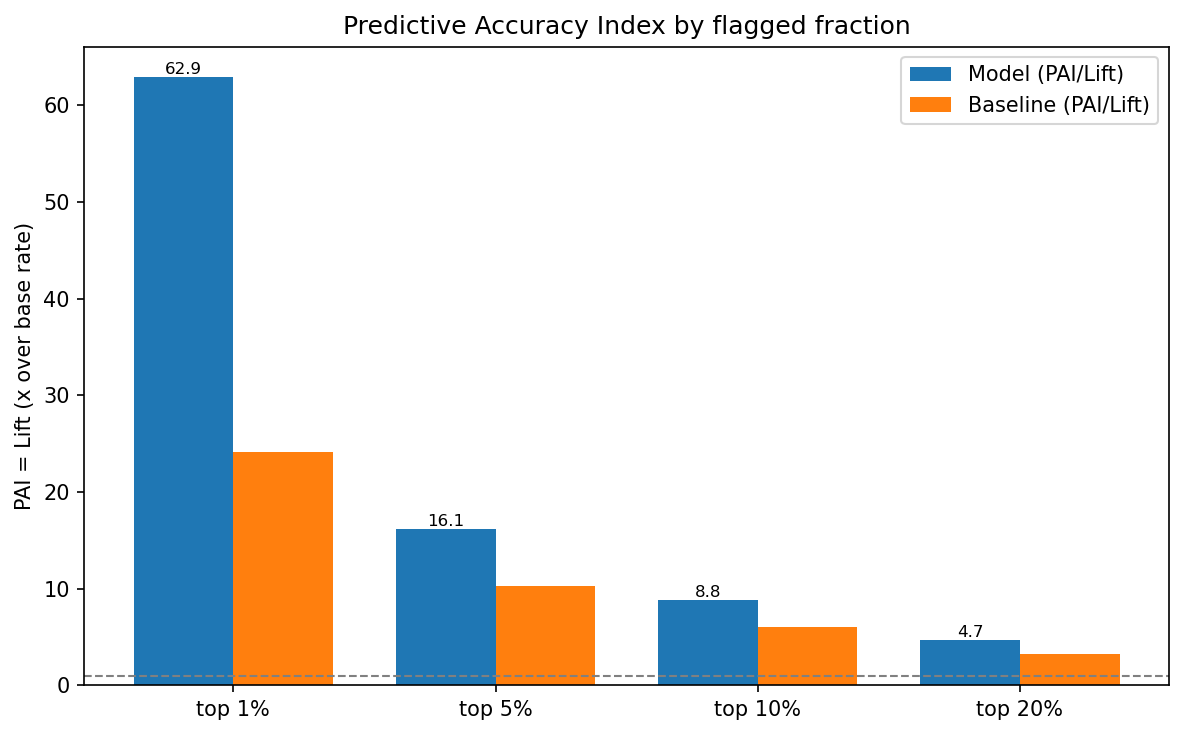}\\[-1pt]
    {\footnotesize (b)}
  \end{minipage}
  \caption{Operational value. (a) Pooled capture (recall) curve: share of crime captured as a function of the share of the map flagged, for the model, the historical-hotspot baseline, the oracle and a random allocation. (b) Predictive accuracy index (lift) of the model versus the baseline at the top $1/5/10/20\%$.}
  \label{fig:capture}
\end{figure}

For deployment the relevant question is how much crime is captured when only a small fraction of the map is flagged. Table~\ref{tab:operational} reports the per-period averaged recall and lift of the model against the historical-hotspot baseline, averaging over the $2{,}390$ evaluated (zone, period) blocks (those containing at least one reported crime), and Figure~\ref{fig:capture} shows the pooled capture curve and the lift bars. Flagging the top $5\%$ of cells \emph{each shift}, the model captures on average $72.1\%$ of that shift's crime at a lift of $14.5\times$, against $42.7\%$ and $8.6\times$ for the static baseline; at the top $1\%$ the gap is starker still ($54.0\%$ vs $19.9\%$ recall). The pooled capture curve (Figure~\ref{fig:capture}a) rises far above both the random diagonal and the baseline and approaches the oracle, and the lift bars (Figure~\ref{fig:capture}b) quantify the same advantage at every operating point. In practical terms, directing patrol or prevention effort at the flagged top $5$--$10\%$ of hexagon--shifts would reach the large majority of reported crime with a small spatial footprint. 

\begin{table}[t]
\centering
\caption{Operational hotspot metrics, averaged over the $2{,}390$ evaluated (zone, period) blocks (top-$k\%$ flagged \emph{each} shift). Recall is the captured share of that shift's crime; lift is the gain over a uniform allocation. The baseline is the static historical-hotspot map. PAI uses the realized flagged area fraction, avoiding artefacts from discrete cell counts flooring below the exact percentage.}
\label{tab:operational}
\begin{tabular}{lcccc}
\toprule
 & \multicolumn{2}{c}{ZIGAT-MAE} & \multicolumn{2}{c}{Historical baseline} \\
\cmidrule(lr){2-3}\cmidrule(lr){4-5}
Flagged & Recall & Lift & Recall & Lift \\
\midrule
top $1\%$  & $54.0\%$ & $56.2\times$ & $19.9\%$ & $20.7\times$ \\
top $5\%$  & $72.1\%$ & $14.5\times$ & $42.7\%$ & $8.6\times$ \\
top $10\%$ & $80.8\%$ & $8.1\times$  & $52.0\%$ & $5.2\times$ \\
top $20\%$ & $90.4\%$ & $4.5\times$  & $61.9\%$ & $3.1\times$ \\
\bottomrule
\end{tabular}
\end{table}

Table~\ref{tab:significance} confirms that the advantage over the historical-hotspot baseline is statistically significant rather than an artefact of the class imbalance. The cluster-bootstrap difference in ROC-AUC is $+0.179$ ($95\%$ CI $[0.127,\,0.224]$) and in average precision $+0.086$ ($95\%$ CI $[0.035,\,0.121]$); in both cases no bootstrap resample reversed the sign, so the interval lies entirely above zero. A label-permutation test, which destroys the association between cells and outcomes (computed on a subsample for computational feasibility), collapses the AUC to chance and yields the smallest attainable $p$-value under $200$ permutations ($p\approx0.005$), confirming that the discrimination reflects genuine signal. A static map that merely memorises past hotspots is therefore not sufficient: the spatio-temporal model adds significant skill on top of it.

\begin{table}[t]
\centering
\caption{Significance tests. The first two rows give the cluster-bootstrap difference (model $-$ baseline) with its $95\%$ CI; the last row gives the observed statistic vs the permutation null.}
\label{tab:significance}
\begin{tabular}{lccc}
\toprule
Test & Estimate & $95\%$ CI & $p$ \\
\midrule
$\Delta$ROC-AUC (model$-$base) & $+0.179$ & $[0.127,\,0.224]$ & $<2\times10^{-3}$ \\
$\Delta$AP (model$-$base)      & $+0.086$ & $[0.035,\,0.121]$ & $<2\times10^{-3}$ \\
Label permutation (AUC)        & $0.945$  & ---               & $\approx0.005$ \\
\bottomrule
\end{tabular}
\end{table}

The predicted risks are well calibrated across the regime that contains the overwhelming majority of observations, with very small prevalence-weighted errors (ECE$_r=7.0\times10^{-4}$, ECE$_p=5.3\times10^{-4}$, Brier $=5.0\times10^{-4}$). This reflects near-exact calibration in the near-zero-risk regime, where $99.84\%$ of hexagon--shift observations lie (predicted $7\times10^{-4}$ vs.\ observed $3\times10^{-4}$). Among the small fraction of cells flagged as elevated-risk, the predicted probability remains rank-consistent with the observed frequency, preserving the ordering the operational metrics rely on, while departing from the diagonal: the model assigns somewhat higher occurrence probabilities than realised in the $0.1$--$0.6$ range and slightly lower in the highest bin. This pattern is the expected, deliberate consequence of the sparsity-aware weighted likelihood \eqref{eq:loss}, which up-weights rare positives to favour recall on the minority class, the operationally relevant objective for an early-warning map. The upper bound on predicted occurrence probability (the most confident populated bin is $[0.6,0.7)$) is likewise not a clamp or training artefact but a property of the zero-inflated Poisson likelihood at a base rate of $3.9\times10^{-4}$: $P(y\!\ge\!1)=(1-\pi)(1-e^{-\lambda})$ approaches one only for cells with both a near-zero structural-zero probability and a high rate, which the data rarely support. 

Furthermore, the probabilistic fit validates the architectural choice of a Poisson over a Negative Binomial count component. The empirical variance-to-mean ratio (VMR) of the realised non-zero counts remains strictly below $1.5$ in every zone, indicating an absence of massive over-dispersion in the active instances. By avoiding the Zero-Inflated Negative Binomial (ZINB) formulation, the model avoids unnecessary parametric complexity while maintaining rigorous intensity calibration across all populated risk bins.

\begin{figure}[t]
  \centering
  \begin{minipage}[t]{0.49\linewidth}\centering
    \includegraphics[width=\linewidth]{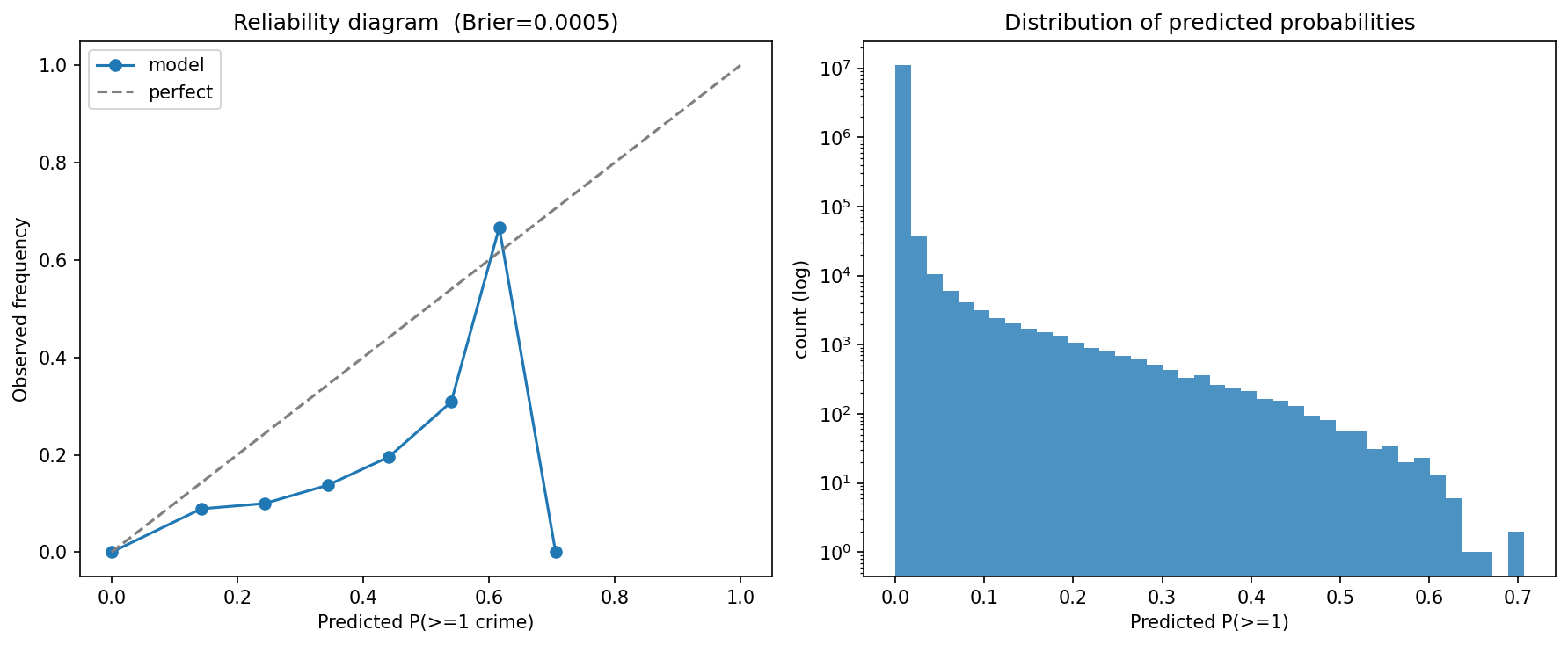}\\[-1pt]
    {\footnotesize (a)}
  \end{minipage}\hfill
  \begin{minipage}[t]{0.49\linewidth}\centering
    \includegraphics[width=\linewidth]{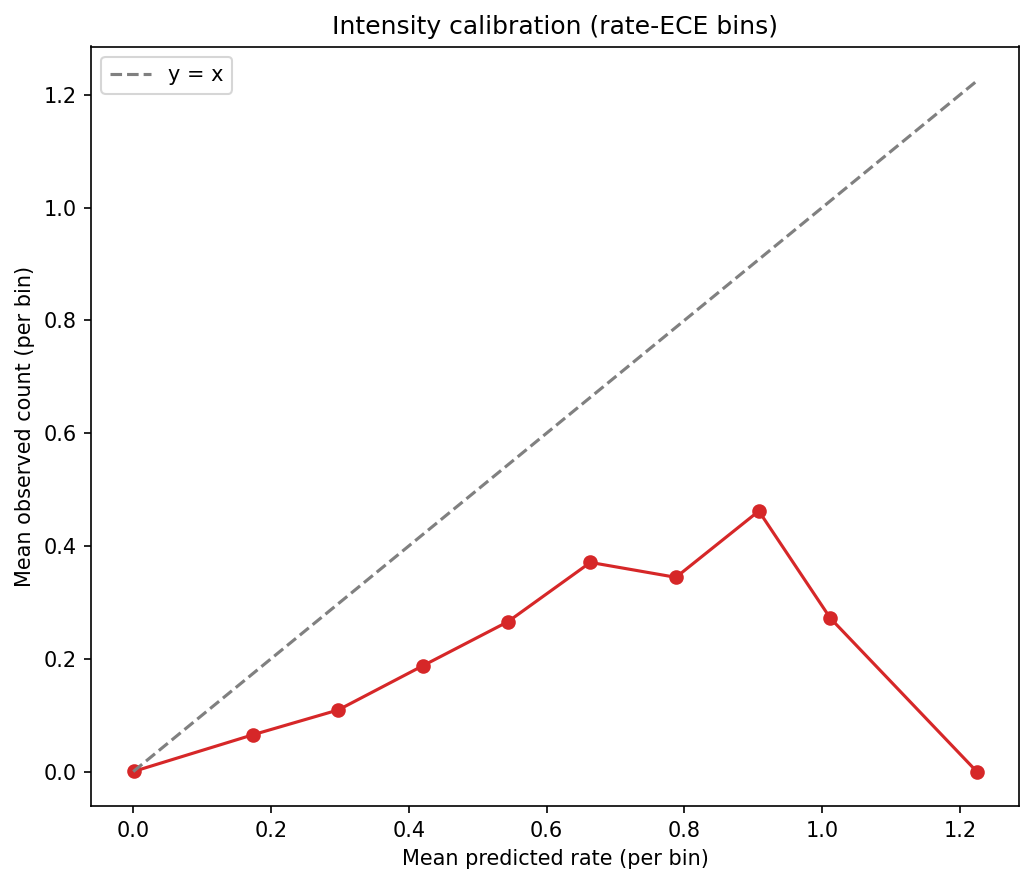}\\[-1pt]
    {\footnotesize (b)}
  \end{minipage}
  \caption{Calibration. (a) Reliability diagram for the occurrence probability $P(y\!\ge\!1)$ with the distribution of predicted probabilities; (b) intensity calibration of the predicted ZIP rate against the mean observed count per risk bin. Points close to the diagonal indicate well-calibrated predictions.}
  \label{fig:calibration}
\end{figure}

\begin{table}[t]
\centering
\caption{Probability reliability: predicted occurrence probability versus observed frequency, by bin (populated bins only). $n$ is the number of hexagon--shift observations in the bin.}
\label{tab:reliability}
\begin{tabular}{lrrr}
\toprule
Bin & $n$ & Mean pred.\ $P(y\!\ge\!1)$ & Observed freq. \\
\midrule
$[0.0,0.1)$ & 11{,}088{,}184 & 0.0007 & 0.0003 \\
$[0.1,0.2)$ & 10{,}319 & 0.143 & 0.089 \\
$[0.2,0.3)$ & 4{,}250 & 0.243 & 0.100 \\
$[0.3,0.4)$ & 1{,}781 & 0.344 & 0.138 \\
$[0.4,0.5)$ & 721   & 0.441 & 0.196 \\
$[0.5,0.6)$ & 201   & 0.540 & 0.308 \\
$[0.6,0.7)$ & 21    & 0.616 & 0.667 \\
\bottomrule
\end{tabular}
\end{table}

\subsection{Crime concentration}\label{sec:concentration}
\begin{figure}[t]
  \centering
  \includegraphics[width=0.75\linewidth]{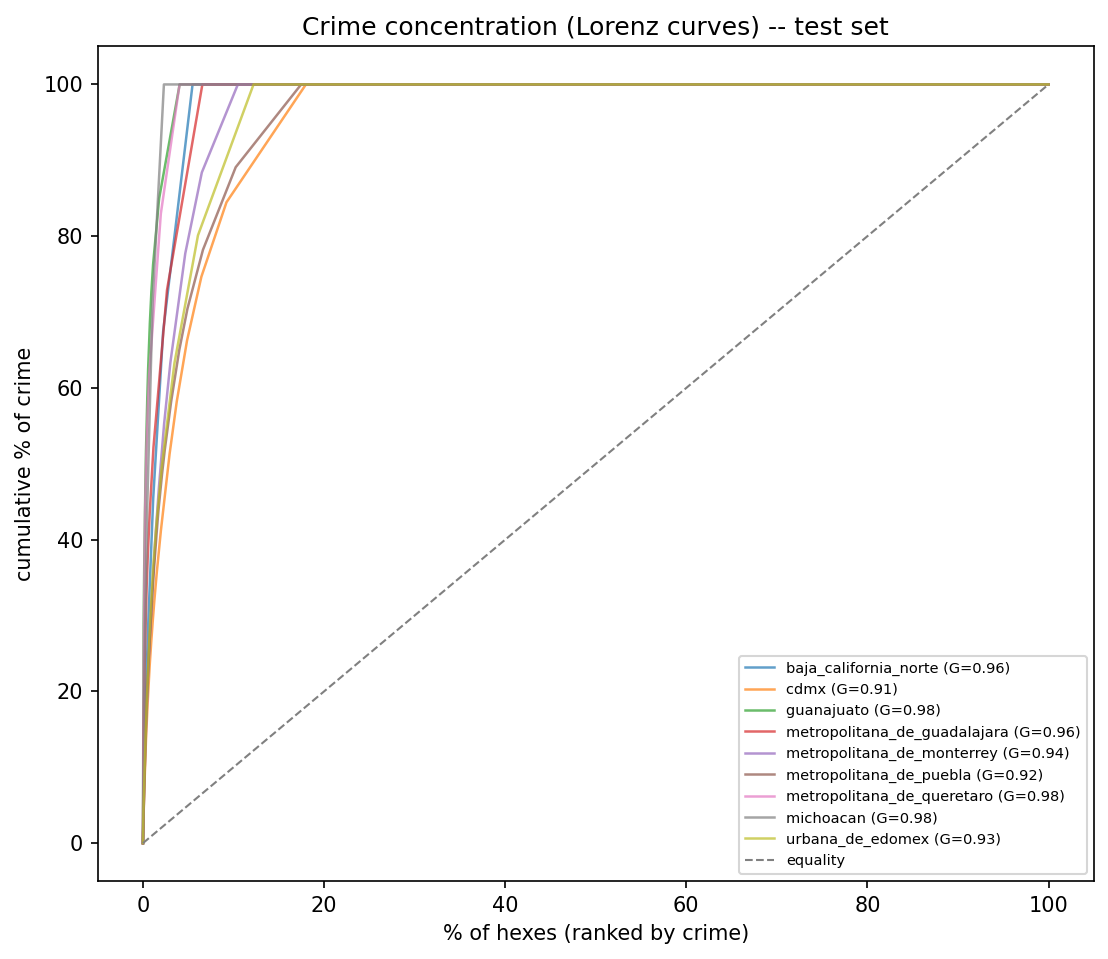}
  \caption{Lorenz curves of cell-level crime concentration per zone (with Gini coefficients). The further a curve bows from the diagonal, the more crime is concentrated in a small number of hexagons.}
  \label{fig:lorenz}
\end{figure}

The structure the model exploits is the extreme spatial concentration of crime, documented in Table~\ref{tab:concentration} and the Lorenz curves of Figure~\ref{fig:lorenz}. Pooled over all zones, the Gini coefficient of the cell-level crime distribution is $0.963$: the top $5\%$ of cells account for $88.8\%$ and the top $1\%$ for $49.4\%$ of all reported crime, while $92.6\%$ of cells recorded no crime at all during the test window. Concentration is high in every zone and most extreme in Michoac\'an, Guanajuato and Quer\'etaro (Gini $\approx0.98$; the top $5\%$ of cells contain essentially all crime), and least extreme, though still very high, in CDMX (Gini $0.910$, top $5\%$ share $66.8\%$). These figures are an empirical instance of the criminological \emph{law of crime concentration} \citep{weisburd2015} and explain why a model that ranks the few high-risk cells correctly can capture most crime from a small flagged fraction.

\begin{table}[t]
\centering
\small
\caption{Crime concentration on the test set. Gini of the cell-level count distribution; share of all crime in the top $1/5/10\%$ of cells; share of cells with zero crime; and total reported crimes.}
\label{tab:concentration}
\begin{tabular}{lrrrrr}
\toprule
Zone & Gini & top $1\%$ & top $5\%$ & top $10\%$ & \%\,zero \\
\midrule
\textsc{Global}     & 0.963 & 49.4\% & 88.8\% & 100\% & 92.6\% \\
\midrule
Baja California (N.)& 0.963 & 40.9\% & 95.1\% & 100\% & 94.5\% \\
CDMX                & 0.910 & 27.4\% & 66.8\% & 85.8\% & 82.0\% \\
Guanajuato          & 0.984 & 73.6\% & 100\%  & 100\% & 95.9\% \\
Guadalajara (metro) & 0.963 & 48.7\% & 89.0\% & 100\% & 93.4\% \\
Monterrey (metro)   & 0.943 & 31.5\% & 79.6\% & 98.5\% & 89.5\% \\
Puebla (metro)      & 0.920 & 30.2\% & 70.5\% & 88.2\% & 82.5\% \\
Quer\'etaro (metro) & 0.982 & 66.3\% & 100\%  & 100\% & 96.0\% \\
Michoac\'an         & 0.984 & 67.6\% & 100\%  & 100\% & 97.7\% \\
Edomex (urban)      & 0.932 & 32.5\% & 72.8\% & 92.7\% & 87.8\% \\
\bottomrule
\end{tabular}
\end{table}

\begin{figure}[t]
  \centering
  \includegraphics[width=0.75\linewidth]{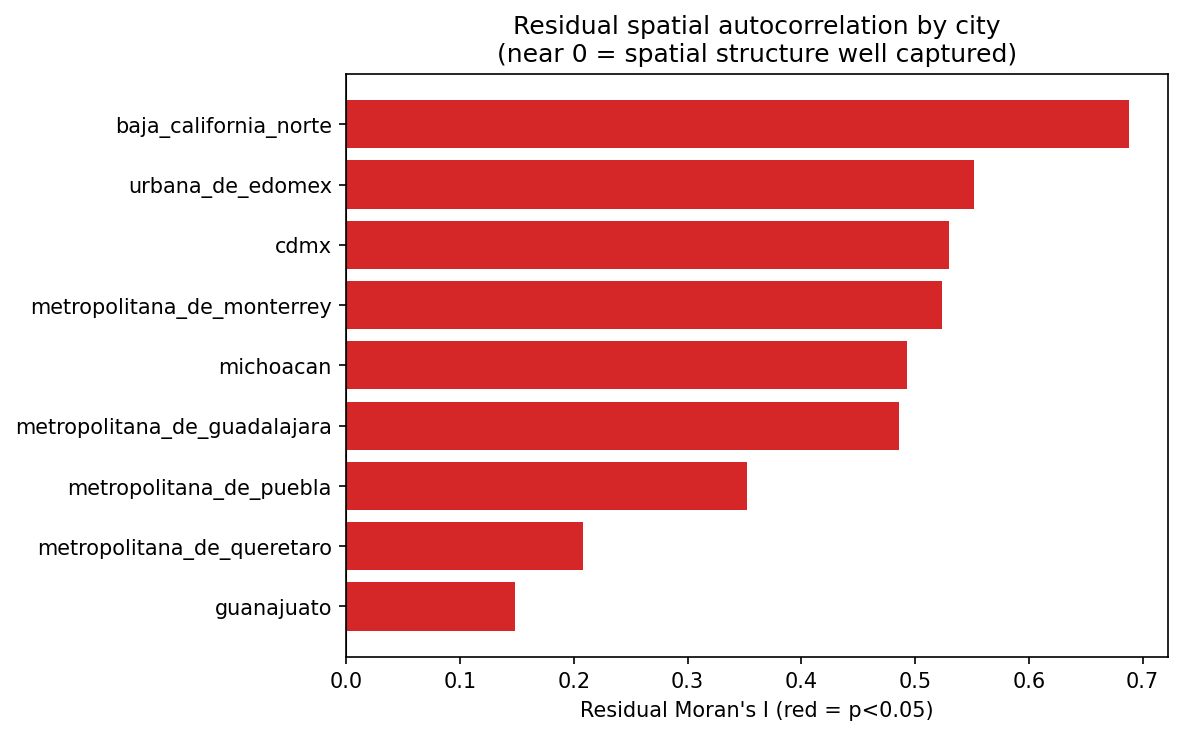}
  \caption{Residual Moran's~$I$ by zone (bars in red are significant at $p<0.05$). Values near zero would indicate that spatial structure has been fully captured; the consistently positive values show that clustered residual risk remains.}
  \label{fig:moran}
\end{figure}

Table \ref{tab:moran} and Figure \ref{fig:moran} report Moran's $I$ of the residual field per zone. The residuals exhibit significant positive spatial autocorrelation in all nine zones (permutation $p \approx 0.005$ throughout), ranging from $I=0.148$ in Guanajuato to $I=0.688$ in Baja California. While the graph-attention backbone effectively captures the primary spatial structures required to rank cells accurately for operational deployment, the presence of clustered residual error indicates the high complexity of urban crime dynamics. We interpret this residual autocorrelation as a reflection of localized, unobserved criminogenic factors that fall outside the current feature space. Rather than detracting from the aggregate forecasting skill, this metric provides a practical signal, highlighting specific neighbourhoods where predictions can be supplemented by domain expertise and identifying clear avenues for future architectural refinement (Section \ref{sec:discussion}).

\begin{table}[t]
\centering
\small
\caption{Residual spatial autocorrelation. Moran's~$I$ of the per-cell residual field with permutation $p$-value; $n_{\text{vertices}}$ is the number of cells. Positive values indicate clustered, unexplained residual structure.}
\label{tab:moran}
\begin{tabular}{lrrr}
\toprule
Zone & $n_{\text{vertices}}$ & Moran's $I$ & $p$ \\
\midrule
Baja California (N.)& 2647 & $+0.688$ & $\approx0.005$ \\
CDMX                & 1767 & $+0.529$ & $\approx0.005$ \\
Guanajuato          & 4196 & $+0.148$ & $\approx0.005$ \\
Guadalajara (metro) & 2408 & $+0.486$ & $\approx0.005$ \\
Monterrey (metro)   & 1584 & $+0.523$ & $\approx0.005$ \\
Puebla (metro)      &  996 & $+0.352$ & $\approx0.005$ \\
Quer\'etaro (metro) & 2176 & $+0.208$ & $\approx0.005$ \\
Michoac\'an         & 2549 & $+0.493$ & $\approx0.005$ \\
Edomex (urban)      & 1695 & $+0.552$ & $\approx0.005$ \\
\bottomrule
\end{tabular}
\end{table}

\subsection{Temporal robustness}\label{sec:temporal}
\begin{figure}[t]
  \centering
  \includegraphics[width=0.75\linewidth]{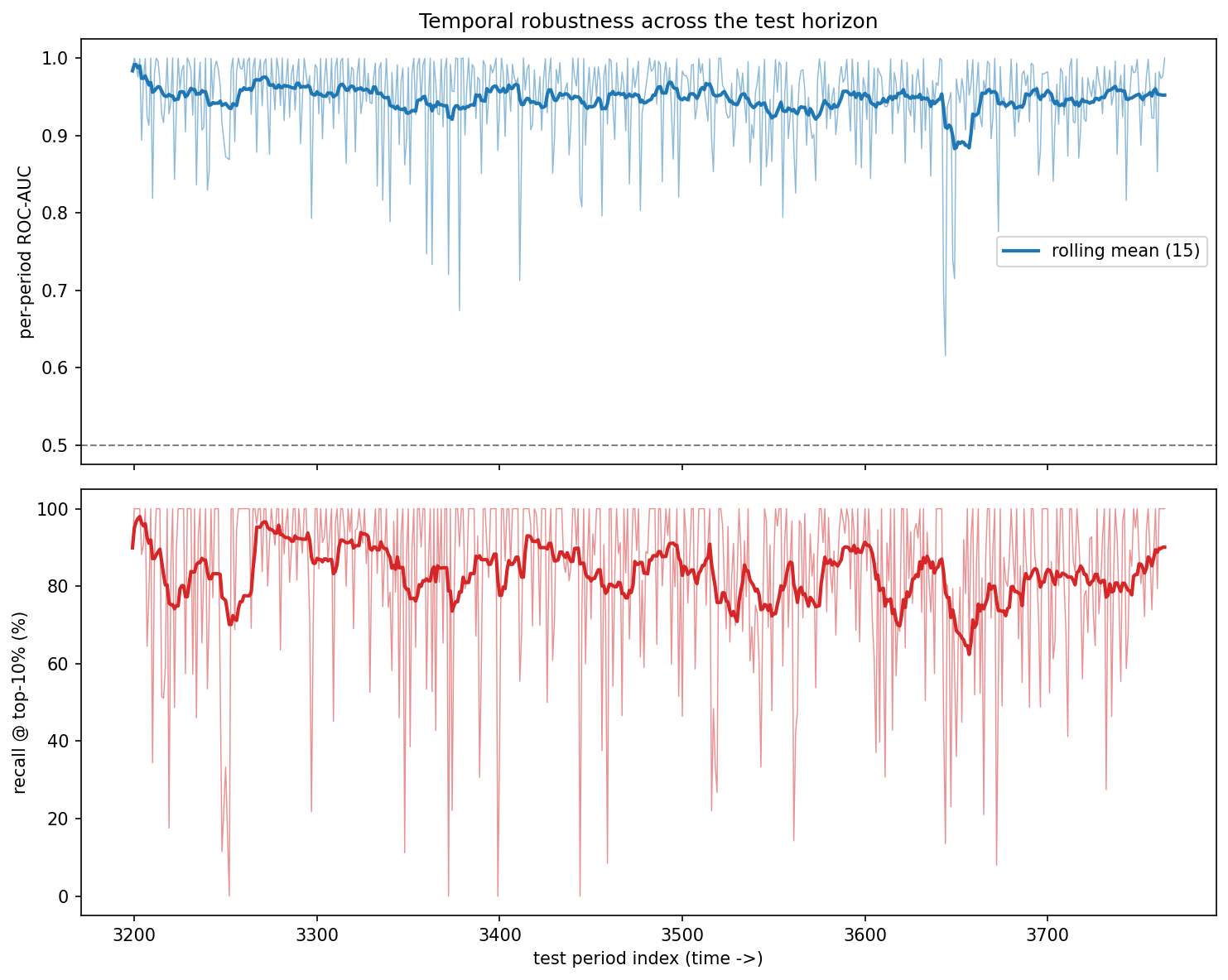}
  \caption{Temporal robustness across the test horizon. Per-period ROC-AUC (top) and recall at the top $10\%$ (bottom), with a $15$-period rolling mean. Both decline slowly but significantly, indicating gradual concept drift.}
  \label{fig:drift}
\end{figure}

Figure~\ref{fig:drift} traces the per-period ROC-AUC and top-$10\%$ recall across the $566$-period ($\approx$ six-month) test horizon. Performance remains high throughout, but a Mann--Kendall test detects a small yet statistically significant downward trend in both series (AUC: $\tau=-0.091$, $p=1.3\times 10^{-3}$; recall@$10\%$: $\tau=-0.102$, $p=2.0\times10^{-4}$). The decline is mild relative to the absolute level, but its significance indicates measurable concept drift as the forecast horizon lengthens away from the training cutoff, and supports a policy of periodic retraining in deployment rather than a single static model.

\begin{figure}[t]
  \centering
  \includegraphics[width=0.75\linewidth]{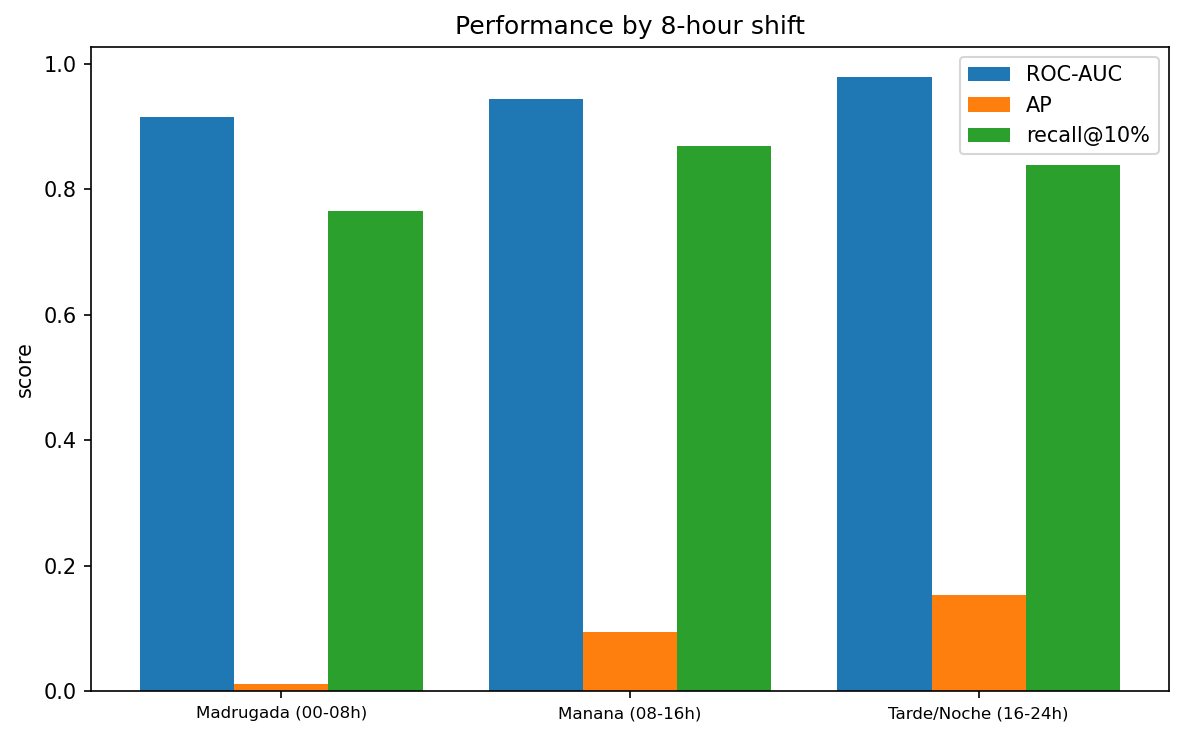}
  \caption{Discrimination and top-tier recall by eight-hour shift. The model is effective in all shifts and strongest in the evening.}
  \label{fig:shift}
\end{figure}

Table~\ref{tab:shift} breaks the results down by shift, and Figure~\ref{fig:shift} visualises them. Discrimination is strong in every shift and highest in the evening (\emph{Evening}, AUC $0.978$), whose higher prevalence and AP make it the easiest to rank; the early-morning shift (\emph{Early morning}) is the hardest (AUC $0.916$). Most reported crime occurs in the daytime shift, which dominates the event count. The model is also stable across the week: weekend and weekday ROC-AUC are $0.949$ and $0.940$ with top-$10\%$ recall of $86.8\%$ and $88.2\%$ respectively, despite a slightly higher weekday event rate, indicating that the forecasts do not hinge on a particular temporal regime.

\begin{table}[t]
\centering
\caption{Performance by eight-hour shift. Events is the number of reported crimes in the shift; metrics as in Table~\ref{tab:master}. One event lacked an assigned shift during preprocessing, hence the small discrepancy between the shift totals ($4{,}340$) and the global count ($4{,}335$).}
\label{tab:shift}
\begin{tabular}{lrrrrr}
\toprule
Shift & Events & ROC-AUC & AP & R@10\% & PAI@5\% \\
\midrule
Early morning (00--08h)    &   387 & 0.916 & 0.012 & 76.6\% & 11.9 \\
Daytime (08--16h)     & 3{,}365 & 0.943 & 0.094 & 86.9\% & 15.7 \\
Evening (16--24h)  &   588 & 0.978 & 0.153 & 83.9\% & 15.2 \\
\bottomrule
\end{tabular}
\end{table}

\subsection{Discussion}\label{sec:discussion}
To isolate the contribution of the supervised ZIP fine-tuning,
Table~\ref{tab:ablation} compares the full ZIGAT-MAE against a purely
self-supervised baseline: the MAE-pretrained encoder whose ZIP head has
\emph{not} been fine-tuned. The self-supervised representation alone already
separates crime from no-crime cells above chance (ROC-AUC $0.600$), which
indicates that the masked-attribute pretext task learns transferable urban
structure rather than noise. On its own, however, it is operationally weak:
average precision is only $0.002$, top-$5\%$ recall $0.193$, NDCG@5\% $0.099$, and the intensity calibration error is an order of magnitude larger
($\text{ECE}_r = 0.00435$). Supervised fine-tuning is what converts this structural prior into actionable risk stratification. It raises ROC-AUC from $0.600$ to $0.942$, average precision from $0.002$ to $0.076$ (a $38\times$ increase), top-$5\%$ recall from $0.193$ to $0.806$, and NDCG@5\% from $0.099$ to $0.505$, while reducing the intensity calibration error roughly six-fold (from $0.00435$ to $0.00070$). The pretext task therefore supplies a transferable representation of the urban graph, and the supervised ZIP heads turn that representation into precise, well-calibrated forecasts suitable for operational use.

\begin{table}[t]
\centering
\footnotesize
\caption{Comparison against competing models on the pooled test set, under an independently implemented identical metric suite. The ranking metrics (ROC-AUC, AP, R@5\%, PAI@5\%, NDCG@5\%) depend only on the predicted
risk ordering; ECE$_r$ is the intensity calibration error. Best per column in \textbf{bold}
(ECE$_r$ excluded; see text). The kernel-density and historical baselines attain a low ECE$_r$
only by predicting a near-constant rate, so their calibration is not informative. Trained graph
baselines (ST-GCN, GAT, ZINB-GNN) are reported from their best-validation checkpoint under a
matched training budget.}
\label{tab:baselines}
\begin{tabular}{lcccccc}
\toprule
Model & ROC-AUC & AP & R@5\% & PAI@5\% & NDCG@5\% & ECE$_r$ \\
\midrule
ZIGAT-MAE   & 0.943 $\pm 0.04$ & 0.076 $\pm 0.015$ & \textbf{0.807 $\pm \textbf{0.02}$} & \textbf{16.1 $\pm \textbf{0.11}$} & \textbf{0.506 $\pm \textbf{0.08}$} & 0.00069 $\pm 0.00028$\\
\midrule
ST-GCN (graph conv.)   & \textbf{0.944} $\pm \textbf{0.03}$ & 0.035 $\pm 0.012$& 0.799 $\pm 0.05$& 16.0 $\pm 0.23$& 0.451 $\pm 0.06$& 0.00124 $\pm 0.00035$\\
GAT (graph attention)       & 0.942 $\pm 0.01$& 0.071 $\pm 0.01$& 0.691 $\pm 0.07$& 15.5 $\pm 0.23$& 0.453 $\pm 0.07$& 0.00057 $\pm 0.00064$\\
ZINB-GNN (zero-infl. NB)    & 0.904 $\pm 0.05$& 0.053 $\pm 0.019$& 0.781 $\pm 0.04$& 15.6 $\pm 0.24$& 0.491 $\pm 0.08$& 0.00043 $\pm 0.00016$\\
Self-exciting (Hawkes/ETAS) & 0.880 $\pm 0.04$& \textbf{0.178} $\pm \textbf{0.024}$& 0.710 $\pm 0.03$& 14.2 $\pm 0.45$& 0.459 $\pm 0.02$& 0.00034 $\pm 0.00078$\\
KDE-on-graph     & 0.912 $\pm 0.09$& 0.011 $\pm 0.013$& 0.548 $\pm 0.02$& 11.0 $\pm 0.07$& 0.298 $\pm 0.03$& 0.00033$\pm 0.00071$ \\
Historical hotspot          & 0.768 $\pm 0.02$& 0.010 $\pm 0.007$& 0.515 $\pm 0.09$& 10.3 $\pm 0.23$& 0.284 $\pm 0.01$& 0.00033 $\pm 0.00014$\\
\bottomrule
\end{tabular}
\end{table}

\subsubsection{Comparison with competing models} \label{sec:baselines_discussion}
Table~\ref{tab:baselines} situates ZIGAT-MAE against six competing predictors evaluated under an
identical metric suite on the pooled test set. Three are learned graph networks trained on the same
graph and features under a matched budget: a graph-convolutional spatio-temporal network (ST-GCN)
\citep{yu2018stgcn,li2018dcrnn}; a graph-attention network (GAT) that keeps the ZIP head but removes
the context conditioning and self-supervised pretraining \citep{velickovic2018gat}; and a
zero-inflated negative-binomial graph network (ZINB-GNN) that replaces the ZIP likelihood with the
more flexible negative binomial \citep{wang2024stmgnnzinb,zhang2024sczag}. The remaining three are
domain baselines: a discrete-time self-exciting (Hawkes/ETAS) near-repeat model
\citep{mohler2011selfexciting,hawkes1971}, a kernel-density hotspot diffused over the cell graph
\citep{chainey2008hotspot}, and the historical-hotspot persistence baseline. 

The principal result is that ZIGAT-MAE is the strongest \emph{operational} predictor: it attains the best recall, lift and ranking quality at the deployable top-$5\%$ budget (R@$5\%=0.807$, PAI@$5\%=16.1$, NDCG@$5\%=0.506$), ahead of every competitor, including the three other graph networks. Since the operational role of the map is to flag a small fraction of cells for finite preventive resources, this is the comparison most relevant to deployment. Against the classical methods still used in practice (kernel-density and historical hotspots) the improvement is large and uniform across every metric. Their very low ECE$_r$ is not evidence of good calibration: a predictor that emits an almost constant, near-zero rate is trivially well calibrated in aggregate while being operationally useless, as their ranking metrics show.

Among the learned graph networks, raw discrimination is statistically indistinguishable (ROC-AUC $0.943$, $0.944$ and $0.942$ for our model, ST-GCN and GAT; ZINB-GNN trails slightly at $0.904$), so the full architecture's advantage lies elsewhere. It leads all three on operational recall and ranking quality (R@$5\%$ $0.807$ vs.\ $0.799$, $0.691$, $0.781$; NDCG@$5\%$ $0.506$ vs.\ $0.451$, $0.453$, $0.491$), and its average precision is matched only by GAT and clearly exceeds ST-GCN. Two of these comparisons are deliberately diagnostic. The GAT baseline isolates attention from the rest of the architecture: it recovers the discrimination and a comparable average precision, but without the context conditioning and pretraining it does not reach the full model's operational recall or ranking (indicating that those components, rather than attention alone, drive the deployable performance). The ZINB-GNN isolates the likelihood: replacing the zero-inflated Poisson with the more flexible negative binomial improves no ranking metric and lowers discrimination, which supports the ZIP choice for this prevalence regime over the heavier negative-binomial parameterisation. Calibration errors across the graph models are all small and of the same order, with our model better calibrated than ST-GCN.

The single metric on which our model is clearly surpassed is average precision, where the self-exciting model is substantially higher. This is an informative rather than an adverse result. A self-exciting process concentrates its mass on cells with very recent events, making it an extremely precise near-repeat detector that AP (which integrates precision across the entire ranking) rewards; however, it captures less crime at the operational budget and has lower overall discrimination (ROC-AUC $0.880$ vs.\ $0.943$), because it is largely blind to risk that does not lie in the immediate wake of a recent incident. The two models thus express a precision--coverage trade-off: the self-exciting baseline is sharper on a handful of near-repeat cells, whereas ZIGAT-MAE offers broader, better-ranked coverage of the deployable shortlist. This is consistent with our own spatial-consistency diagnostic: the significantly positive residual Moran's $I$ showed that the model does not fully absorb the near-repeat structure the self-exciting baseline exploits. It points to a natural extension (hybridising the graph model's broad risk surface with an explicit self-exciting term for short-range contagion) rather than to a deficiency in the present design.

In summary, ZIGAT-MAE is the best operational model across the recall, lift and ranking metrics at the deployable budget; it decisively outperforms the deployed classical baselines on every metric, matches the other graph networks on discrimination while leading them on operational recall and ranking. The one baseline to exceed it on a single metric (the self-exciting model on average precision) does so by exploiting short-range contagion structure that our residual analysis independently identified as unmodelled, which motivates a hybrid extension rather than indicating a deficiency.

\begin{table}[t]
\centering
\scriptsize
\caption{Effect of supervised ZIP fine-tuning. ``MAE backbone'' uses the
self-supervised encoder with an un-fine-tuned ZIP head; ``Full'' is the
fine-tuned model. All metrics on the pooled test set.}
\label{tab:ablation}
\begin{tabular}{lcccccc}
\toprule
Model & ROC-AUC & AP & R@5\% & PAI@5\% & NDCG@5\% & ECE$_r$ \\
\midrule
Full (fine-tuned)             & 0.942 $\pm$ 0.03 & 0.076 $\pm$ 0.017 & 0.806 $\pm$ 0.01 & 16.1 $\pm$ 0.04 & 0.505 $\pm$ 0.06 & 0.00070 $\pm$ 0.00029 \\
MAE backbone (no fine-tuning) & 0.600 $\pm$ 0.05 & 0.002 $\pm$ 0.003 & 0.193 $\pm$ 0.02 &  3.9 $\pm$ 0.02 & 0.099 $\pm$ 0.01 & 0.00435 $\pm$ 0.00016 \\
\bottomrule
\end{tabular}
\end{table}

\begin{figure}[t]
  \centering
  \includegraphics[width=0.85\linewidth]{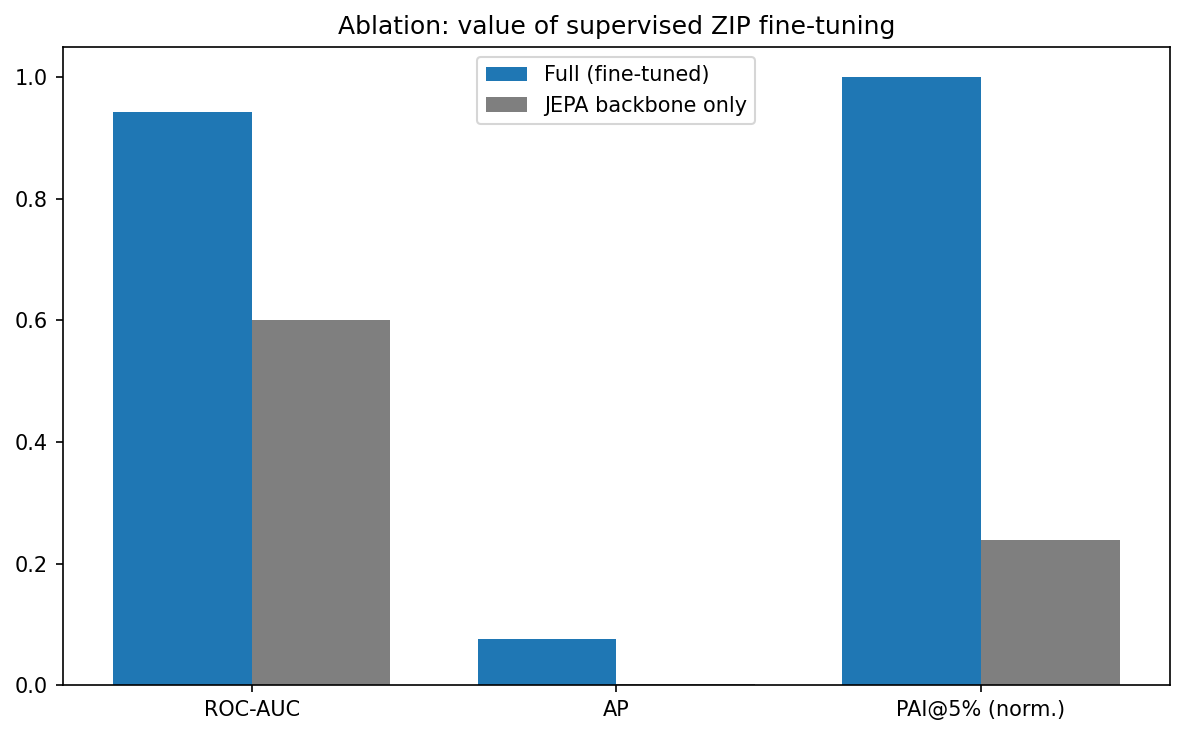}
  \caption{Ablation: ROC-AUC, average precision and normalised top-$5\%$ lift for the self-supervised backbone alone versus the fine-tuned model. Supervised fine-tuning is responsible for the bulk of the operational skill.}
  \label{fig:ablation}
\end{figure}

\subsubsection{Summary and limitations} \label{sec:summary_limitations}
Taken together, the discrimination, calibration, concentration and competing-model results above support three conclusions. First, ZIGAT-MAE delivers strong, well-calibrated discrimination (with the caveat that the highest-risk tail is calibrated in rank rather than absolute probability) under extreme sparsity: pooled ROC-AUC of $0.942$ and an average precision two orders of magnitude above the prevalence, with calibration errors below $10^{-3}$. Second, this accuracy translates into
operational value: flagging only the top $5\%$ of the map each shift captures about $72\%$ of that shift's crime, a large and statistically significant improvement over a static historical-hotspot map, and the gain holds across zones, shifts and days of the week. Third, the same single model transfers across nine heterogeneous metropolitan zones, suggesting that the spatio-temporal regularities of urban crime risk are largely shared rather than idiosyncratic, and the ablation shows that self-supervised pretraining and supervised ZIP fine-tuning play complementary roles, the latter accounting for the bulk of the operational skill.

These strengths are bounded by limitations that temper any operational claim, several of which the comparison above makes concrete. The residuals retain significant positive spatial autocorrelation in every zone, so some neighbourhood structure is still under-modelled; the same structure is what allows the self-exciting baseline to surpass our model on average precision (Section~\ref{sec:baselines_discussion}). A negative-binomial count component, deeper or longer-range message passing, or an explicit self-exciting term
\citep{mohler2011selfexciting,barman2026fase} are natural avenues to absorb it, with the latter the most directly motivated by our results. Performance also drifts downward slowly but significantly over the six-month horizon (Section~\ref{sec:temporal}), implying that deployment would require
periodic retraining. Most importantly, the target is \emph{reported} crime, not ground-truth victimisation: reporting propensity varies across neighbourhoods and cities, so the maps describe risk of a \emph{reported} event, and the predictions are associational rather than causal. For these reasons the system should inform, not replace, human judgement, and any deployment should monitor the residual-autocorrelation and per-zone metrics over time and weigh the well-documented feedback-loop and equity concerns of predictive policing \citep{lum2016predict,barman2026fase}.

\subsection{Relevance to the Mexican security context}
\label{sec:mexico}
The practical motivation for this work is acute in the setting it targets. In the most recent national urban-security survey, $63.8\%$ of adults across $91$ Mexican cities considered it unsafe to live in their city at the close of $2025$, a level that has remained above $60\%$ for three consecutive years \citep{inegi2026ensu}. This fear is not diffuse: it attaches to specific micro-environments and routines. The same survey finds perceived insecurity concentrating at street-level cash machines ($\sim$$72\%$), on public transport and in the street (each $\sim$$65\%$), and reports that much of the population has altered everyday behaviour in response, with $42.5\%$ changing how they carry valuables, $38.0\%$ restricting whether minors leave home unaccompanied, and $37.1\%$ avoiding walking near home at night \citep{inegi2026ensu}. Victimisation is correspondingly high: the national victimisation survey estimated $33.5$ million crimes against $23.1$ million victims in $2024$, while $93.2\%$ of offences were never reported or never investigated \citep{inegi2025envipe}. Even the recent, encouraging decline in lethal violence (intentional homicides fell by roughly a tenth in the first half of $2025$, the steepest drop in a decade) remains spatially concentrated, with a small group of states, several of them among the metropolitan zones studied here, accounting for about half of all homicides \citep{inegi2025homicidios,sesnsp2025}.

Two features of this picture make a calibrated, fine-grained risk map directly useful. First, public fear is organised around exactly the micro-places and time windows that our model resolves: an H3 cell over a transit vertex or a commercial street, evaluated by shift, is the natural unit at which both crime and the fear of crime are experienced. Second, the extreme concentration we measure (a Gini coefficient of $0.96$, with the top $5\%$ of cells holding roughly $89\%$ of reported incidents, section~\ref{sec:concentration}) means that the scarce preventive resources of a Mexican municipality can be focused on a very small fraction of the territory without missing most of the harm. In our evaluation, flagging the top $5\%$ of cells each shift recovers on average $72\%$ of the crime reported in that shift. For the people whose routines the survey describes, the value is both informational and operational. A risk estimate that is legible, bounded, and tied to a place and a time can support situational prevention (lighting, patrol timing, transit-station staffing, ATM siting) and can make risk \emph{tractable} rather than omnipresent, replacing a generalised sense of dread with a spatially explicit, actionable expectation.

\subsection{Why is urban crime predictable?}
\label{sec:predictability}
The level of predictability reported here invites a conceptual question: if
short-horizon risk can be anticipated this well, does it follow that offenders behave na\"ively? The criminological evidence points the other way. What the model predicts is not the decision of any individual offender but the \emph{spatial--temporal distribution of opportunity}, and that distribution is stable precisely because it is structural. Routine activity theory \citep{cohen1979routine} holds that a crime requires the convergence in space and time of a motivated offender, a suitable target, and the absence of a capable guardian; crime pattern theory \citep{brantingham1993environment} adds that this convergence is organised by the built environment and by the ordinary, repetitive movement of the population along its activity vertices and paths. Cash machines, transit interchanges, markets and nightlife corridors are not risky by accident; they are stable generators and attractors of opportunity, and they are the very places where the population reports the most fear (Section~\ref{sec:mexico}). Offenders, far from na\"ive, are usually modelled as boundedly rational actors who exploit these recurring opportunities \citep{cornish1986reasoning}. It is the persistence of the opportunity surface, not the carelessness of individuals, that renders the aggregate pattern forecastable.

This reading is consistent with three of our own findings. The extreme spatial
concentration (Section~\ref{sec:concentration}) is a direct expression of the ``law of crime concentration'' at micro-places \citep{weisburd2015}, whereby a small, stable set of locations accounts for a disproportionate share of events over long periods. The significantly positive residual spatial autocorrelation in every zone reflects near-repeat, contagion-like structure (a freshly victimised location and its neighbours carry elevated short-term risk) of the kind formalised by self-exciting point processes \citep{mohler2011selfexciting}; this is residual social structure the model has not fully absorbed, not noise. The strong, regular shift effects, with evening discrimination reaching an AUC of $0.978$, mirror the daily rhythm of routine activity. In short, the predictability we exploit is a property of \emph{collective behaviour and urban form}, not of individual irrationality: crime is forecastable for much the same reason that traffic congestion is, as the emergent regularity of many people following stable routines through a stable environment.

This framing also bounds the claim. Predictability of the risk \emph{surface} is not determinism of individual events: the predicted probabilities remain modest in absolute terms and describe where and when risk is elevated, not which specific cell will register a crime in a given shift. It carries a caution that is central to responsible use, too. Because the pattern is driven by opportunity rather than by a fixed roster of offenders, suppressing activity at the highest-risk cells may displace crime rather than eliminate it, and the structural drivers (the concentration of targets and the absence of guardianship) are ultimately what prevention must address.

\section{Conclusion}\label{sec:conclusion}
This paper introduced ZIGAT-MAE, a context-conditioned zero-inflated graph attention
network for fine-grained urban crime-risk forecasting, evaluated on nine heterogeneous
Mexican metropolitan zones under a strict zero-leakage temporal protocol. The model
addresses the three coupled difficulties that characterise the setting (extreme sparsity
and zero inflation, irregular spatial dependence, and report heterogeneity) by combining
an edge-weighted graph attention backbone, feature-wise linear modulation by exogenous
context, source-specific zero-inflated Poisson heads, and a masked-autoencoder pretext task
over the multi-city graph. Rather than rely on an explicit temporal module, it encodes
temporal structure through engineered history and context features, which keeps the
architecture compact while still resolving risk at the level of an H3 cell and an
eight-hour shift.

Across the nine zones the model attains a pooled ROC-AUC of $0.942$ and an average precision
roughly $150$ times the no-skill prevalence of $3.9\times10^{-4}$, while remaining well
calibrated in aggregate. This statistical accuracy
translates into operational value: flagging only the top $5\%$ of cells each shift recovers
about $72\%$ of that shift's reported crime, a large and statistically significant
improvement over the static historical-hotspot map that represents current practice. A
single shared model achieves this across all nine cities, and a fine-tuning ablation shows
that the self-supervised backbone supplies a transferable structural prior (ROC-AUC $0.600$
on its own) that supervised zero-inflated fine-tuning converts into operational skill
(ROC-AUC $0.942$). We deliberately situate these results against a ladder of competing
models rather than a single baseline (Section~\ref{sec:baselines_discussion}); the comparison
shows that ZIGAT-MAE is the strongest operational predictor at the deployable budget and
dominates the classical hotspot methods on every metric, while remaining honest about where
it does not lead (a standard graph network matches its discrimination, and a self-exciting
near-repeat model achieves higher whole-ranking precision). The model's distinctive strength
is therefore a favourable balance of operational recall, ranking quality and calibration
within a single transferable architecture, not uniform superiority on every axis.

Beyond the engineering result, the study yields a substantive observation about urban crime
itself. The extreme concentration we measure (a Gini coefficient of $0.96$, with the top
$5\%$ of cells accounting for roughly $89\%$ of incidents; Section~\ref{sec:concentration})
and the transfer of a single model across nine cities together indicate that the
spatio-temporal regularities of crime risk are largely shared and structural rather than
idiosyncratic. We argue that this predictability does not imply na\"ive offenders; it
reflects the stability of the urban opportunity surface and of collective routine activity,
consistent with routine activity theory, crime pattern theory and the law of crime
concentration (Section~\ref{sec:predictability}). This reframing matters for how such tools
should be understood and used: the forecasts describe a predictable risk \emph{surface}, not
the determinism of individual events, and the same opportunity structure that makes risk
forecastable also implies that enforcement concentrated on the highest-risk cells may
displace rather than eliminate crime.

These contributions are bounded by limitations that any responsible deployment must weigh.
The residual field retains significant positive spatial autocorrelation in every zone, so
neighbourhood structure remains partly under-modelled (the very structure that lets a
self-exciting baseline outperform the model on average precision) and performance drifts
slowly but significantly over the six-month test horizon (Section~\ref{sec:temporal}),
implying a need for periodic retraining. Most fundamentally, the target is \emph{reported}
crime rather than ground-truth victimisation; in a context where an estimated $93\%$ of
offences go unreported or uninvestigated (Section~\ref{sec:mexico}), the maps describe the
risk of a reported event, and the predictions are associational rather than causal. Because
reporting propensity varies across neighbourhoods and cities, the system can encode and, if
used uncritically, amplify those biases. For these reasons it should inform, not replace,
human judgement, and any deployment should monitor residual-autocorrelation and per-zone
metrics over time and explicitly weigh the well-documented feedback-loop and equity concerns
of predictive policing.

Several directions follow naturally. The most strongly motivated by our own diagnostics is a
hybrid that augments the graph model's broad risk surface with an explicit self-exciting term
for short-range contagion, which the residual analysis identifies as the principal unmodelled
structure; over-dispersed count likelihoods and longer-range or temporally explicit message
passing are complementary avenues. Finally, integrating victimisation-survey
information to partially correct for reporting bias, and pairing any field deployment with
auditing and equity safeguards, are necessary steps before such a system could responsibly
support public-safety decisions. Taken together, our results offer a transparent,
reproducible and honestly characterised foundation for spatio-temporal crime-risk
forecasting, and a template for evaluating such models against the operational and ethical
standards their application demands.





\bibliographystyle{plainnat}

\bibliography{cas-refs}

\end{document}